\ifdefined\pdfminorversion\pdfminorversion=7\relax\fi
\documentclass[10pt,twocolumn,letterpaper]{article}
\usepackage[pagenumbers]{cvpr}

\usepackage[T1]{fontenc}

\usepackage{multirow}
\usepackage{colortbl}
\definecolor{resultblue}{RGB}{233,241,250}

\usepackage{tikz}
\usetikzlibrary{arrows.meta,calc,positioning,decorations.pathreplacing,patterns}

\definecolor{cvprblue}{rgb}{0.21,0.49,0.74}
\usepackage[breaklinks,colorlinks,allcolors=cvprblue]{hyperref}
\usepackage[marginal]{footmisc}

\hypersetup{
  pdftitle={DeSMo: Unlocking the Potential of Image Data for Video DiTs via Decoupling Subject-Motion},
  pdfauthor={Jie Qin, Yiming Hao, Jiayi Zhu, Zhongjin Luo, Xiaoguang Han}
}
\title{DeSMo: Unlocking the Potential of Image Data for Video DiTs via Decoupling Subject-Motion}
\author{Jie Qin\textsuperscript{1}$^{\ref{fn:equal}}$\quad
  Yiming Hao\textsuperscript{1}$^{\ref{fn:equal}}$\quad
  Jiayi Zhu\textsuperscript{1}\quad Zhongjin Luo\textsuperscript{2}\quad
  Xiaoguang Han\textsuperscript{1,3}$^{\ref{fn:corresponding}}$\\
  {\normalsize \textsuperscript{1}SSE, CUHK(SZ)\qquad
  \textsuperscript{2}MMLab, CUHK\qquad \textsuperscript{3}FNii-Shenzhen}}

\makeatletter
\g@addto@macro\@maketitle{%
  \noindent\makebox[\textwidth]{\begin{minipage}{0.90\textwidth}%
\begin{center}
  \begin{minipage}{\textwidth}
    \centering
    \captionsetup{hypcap=false}
    \includegraphics[width=0.96\linewidth]{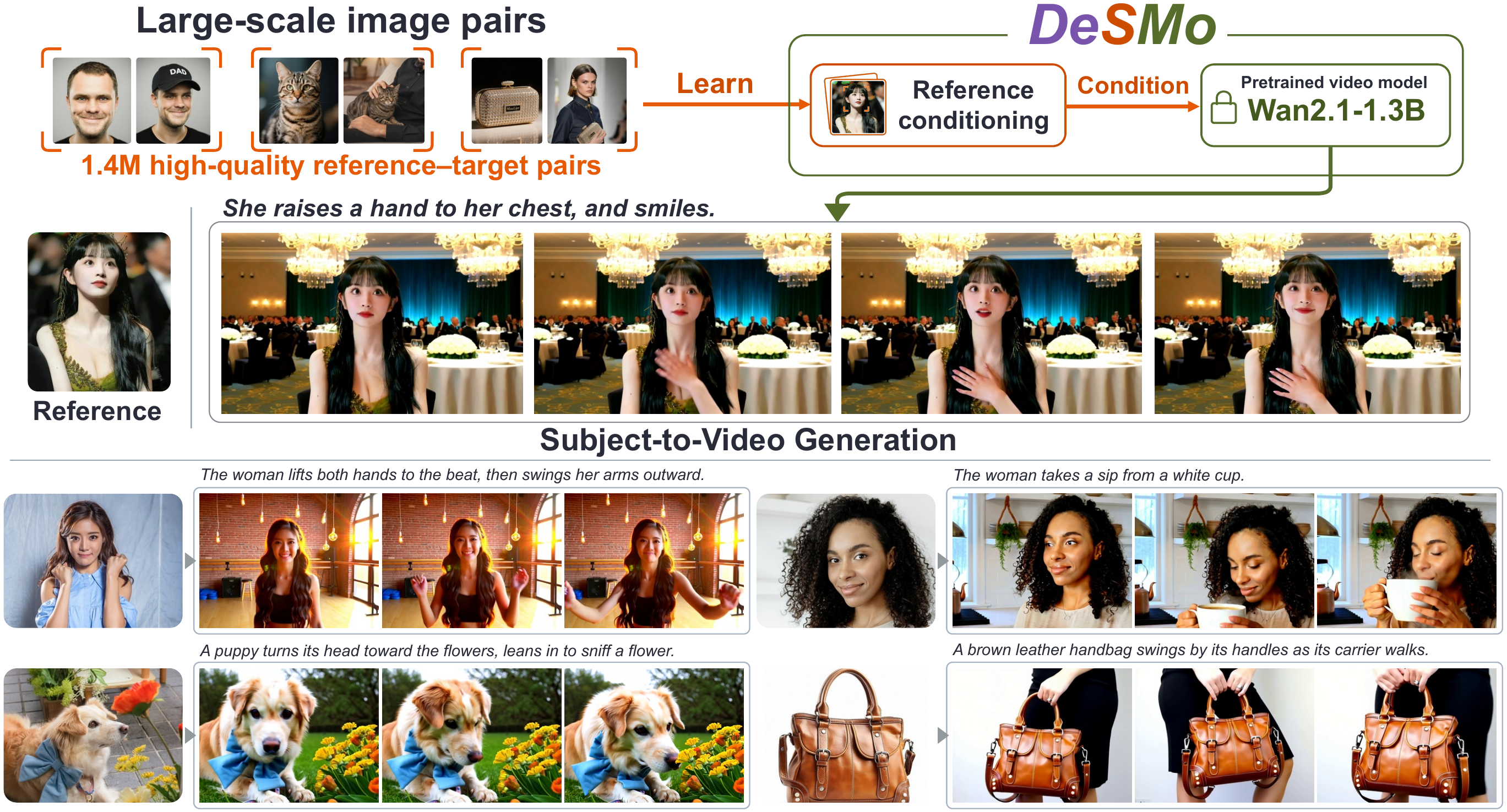}
    \vspace{0pt}
    \captionof{figure}{\textbf{DeSMo} learns reference conditioning from image pairs for subject-driven video generation. By decoupling motion control from reference conditioning, DeSMo learns to preserve the reference subject from 1.4M reference--target image pairs while retaining the motion capabilities of the pretrained Wan2.1-1.3B video model.}
    \label{fig:teaser}
  \end{minipage}
\end{center}%
  \end{minipage}}\par
  \vspace{\dimexpr\topsep+\partopsep\relax}}
\makeatother

\AtBeginEnvironment{abstract}{%
  \setlength{\parskip}{0pt}%
}
\AtEndEnvironment{abstract}{%
  \par\nobreak\vfill
  \noindent Project page: \href{https://qinjie-001.github.io/DeSMo/}{\texttt{qinjie-001.github.io/DeSMo/}}.\par
}

\begin{document}
\maketitle
\footnotetext[1]{\phantomsection\label{fn:equal}Jie Qin and Yiming Hao contribute equally.}
\footnotetext[2]{\phantomsection\label{fn:corresponding}Corresponding author.}
\begin{abstract}
Subject-to-video (S2V) generation requires preserving a reference subject's identity while synthesizing text-guided actions in new contexts. Existing training pipelines commonly learn reference conditioning from image--video pairs, tying the scale and diversity of subject supervision to the availability of suitable target videos. We observe that image pairs depicting the same subject across poses, viewpoints, or scenes already reveal which appearance cues should persist through visual changes, while pretrained video models provide a prior for temporal dynamics. Motivated by this complementarity, we introduce \textbf{De}coupling of \textbf{S}ubject and \textbf{Mo}tion (\textbf{DeSMo}), a novel S2V framework that learns reference conditioning from large-scale image pairs while preserving pretrained motion generation capabilities. DeSMo first trains a motion controller on static clips and ordinary dynamic videos to establish static and dynamic generation modes. It then freezes the controller and pretrained backbone and learns reference conditioning from image pairs under static supervision. An independent reference correction branch decouples reference computation from the controller's intermediate representations, while a learnable aggregation head fuses their velocity predictions with that of the unmodified backbone. This design enables dedicated subject adaptation without paired target videos and supports dynamic video synthesis by switching the controller to its dynamic mode at inference. Built on Wan2.1-1.3B and trained with 1.4M image pairs for reference adaptation, DeSMo outperforms the evaluated 1.3B baselines on six of seven metrics on the Single-Domain split of OpenS2V-Eval.

\end{abstract}

\newpage

\section{Introduction}
\label{sec:introduction}

Recent advances in video diffusion models have enabled the synthesis of detailed scenes and complex actions from textual descriptions~\cite{wan2025,kong2024hunyuanvideo}. Image-to-video (I2V) generation provides visual control through an initial frame that anchors the subject's pose and scene composition~\cite{blattmann2023svd,wan2025}. Subject-to-video (S2V) generation extends this control by using reference images to specify subjects and text prompts to direct their actions in new scenes~\cite{liu2025phantom,hu2025hunyuancustom,jiang2025vace,wang2026refalign}. This requires preserving subject identity and distinctive visual details across changes in pose, viewpoint, and context.

Meeting this requirement remains challenging~\cite{yuan2025opens2v}. Despite advances in reference representations and conditioning mechanisms~\cite{hu2025hunyuancustom,deng2025magref}, existing methods struggle to preserve subject details while following prompts that require substantial changes in pose, viewpoint, or context~\cite{wang2026refalign}. Such control requires learning which appearance cues remain characteristic of the subject across these transformations. A key bottleneck is the available supervision: common S2V pipelines use reference images paired with target videos~\cite{liu2025phantom,hu2025hunyuancustom,jiang2025vace}. Sampling references from the target video simplifies pairing, but can entangle subject identity with pose and background, encouraging reference copying~\cite{chen2025phantomdata}. Constructing identity-consistent pairs across diverse contexts is costly and difficult to scale~\cite{chen2025phantomdata,zhang2025kaleido,zhou2025saber}. This ties the scale and diversity of reference supervision to the availability of suitable target videos. Beyond data availability, shared video-level denoising objectives couple subject appearance with motion and text alignment, potentially diluting supervision for subject correspondence.

Our observation is that image pairs depicting the same subject across different poses, viewpoints, or scenes already show which appearance cues should persist as the output changes. Such pairs supervise subject correspondence across visual transformations without requiring temporal sequences~\cite{tan2024ominicontrol,wu2025uno}. A pretrained video diffusion transformer (DiT) already provides a prior for motion and temporal coherence~\cite{wan2025,kong2024hunyuanvideo}. This complementarity motivates learning reference conditioning from image pairs and drawing on the pretrained video prior for temporal dynamics.

Based on this observation, we introduce \textbf{DeSMo}, a novel framework that learns reference conditioning from large-scale image pairs while preserving the pretrained video generation model's motion generation capabilities (Fig.~\ref{fig:teaser}). This design offers two complementary benefits. First, it enables reference learning without paired target videos, broadening the sources of supervision for subject correspondence. Second, it decouples reference learning from motion control, enabling subject adaptation under static image supervision while preserving the pretrained model's dynamic generation capabilities.

\begin{figure}[!ht]
    \centering
    \includegraphics[width=\linewidth]{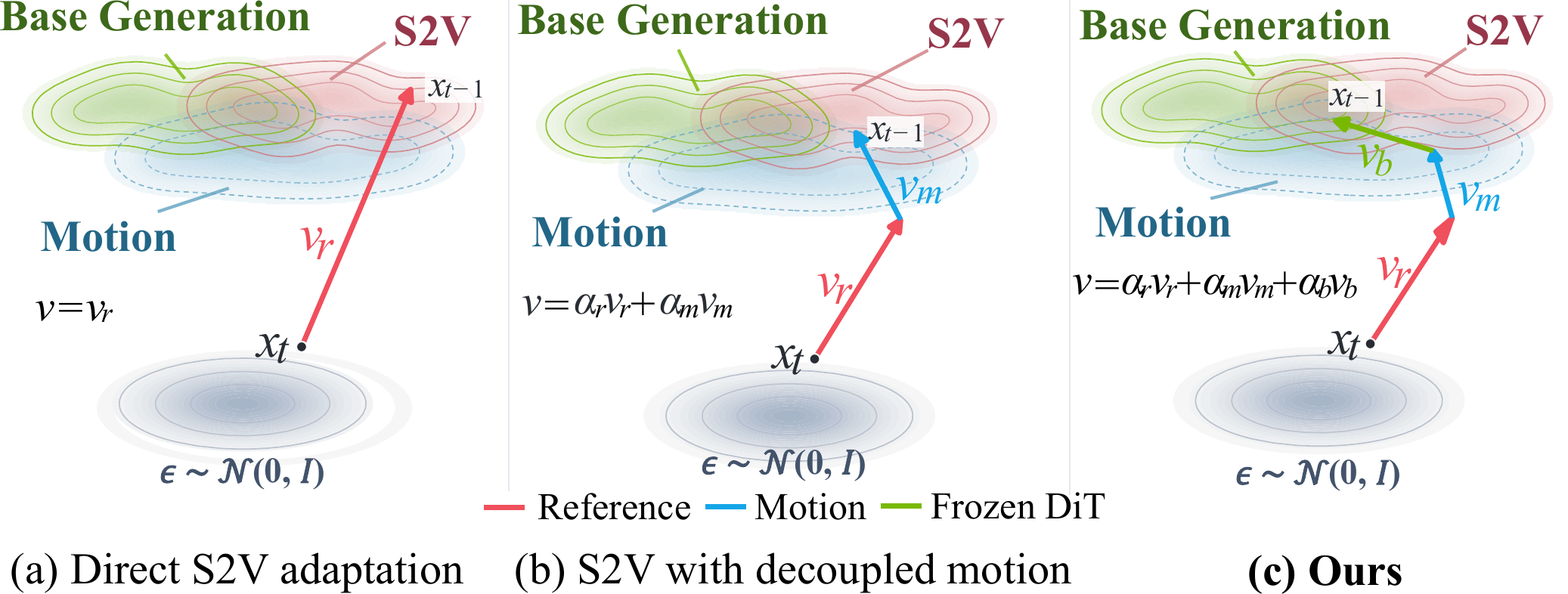}
    \caption{Conceptual comparison of direct S2V adaptation, motion decoupling, and \textbf{DeSMo}. \textbf{DeSMo} combines motion control, base generation, and reference correction to maintain the original distribution of the backbone.}
    \label{fig:velocity}
    \vspace{-12pt}
\end{figure}

Transferring image supervision to video generation requires reconciling static training targets with dynamic outputs~\cite{chefer2024stillmoving,wu2024customcrafter,kim2025zeroshot}. Repeating each target image across frames preserves the video model's temporal input structure, and a motion controller can accommodate these static targets during reference learning~\cite{chefer2024stillmoving}. When reference adaptation shares the controller's computation path, it may rely on intermediate features specific to the static mode. Switching to dynamic generation changes these features even when the controller's parameters remain frozen. Reference injection can also alter the backbone's generation behavior by modifying its hidden states. We therefore isolate reference computation from motion control and retain a separate prediction from the unmodified backbone, as illustrated in Fig.~\ref{fig:velocity}. The reference path addresses coupling to the controller's intermediate features, while the backbone prediction supplies the pretrained video prior during fusion.

DeSMo operationalizes these principles through a two-stage training procedure. Stage~I trains a motion controller on repeated-image clips and dynamic videos, establishing static and dynamic generation modes. Stage~II freezes the controller and pretrained backbone and learns reference conditioning from 1.4M image pairs in a branch whose hidden states are computed separately from those of the motion controller. The motion controller operates in the static mode to accommodate the image-derived targets. A learnable aggregation head fuses the final velocity predictions of the motion controller, reference correction branch, and base generation, allowing reference conditioning and the pretrained video prior to jointly guide generation. At inference, we switch the motion controller to its dynamic mode to synthesize videos with the learned reference conditioning. Experiments demonstrate that DeSMo, built on Wan2.1-1.3B with image-only reference learning in Stage~II, outperforms the evaluated 1.3B baselines on six of seven metrics on the Single-Domain split of OpenS2V-Eval~\cite{yuan2025opens2v}.

To summarize, our contributions are threefold:
\begin{itemize}
    \item We introduce DeSMo, a novel S2V framework that learns reference conditioning from image pairs alone during subject adaptation, removing the requirement for paired target videos and enabling large-scale image supervision.
    \item We decouple motion control from reference conditioning through independent branches with learnable prediction fusion, enabling subject adaptation from image pairs while preserving dynamic generation capabilities.
    \item Extensive experiments demonstrate that DeSMo outperforms the evaluated state-of-the-art S2V baselines with comparable backbone sizes on six of seven metrics on the Single-Domain split of OpenS2V-Eval.
\end{itemize}

\section{Related Work}
\label{sec:related}

\paragraph{Subject-Driven Video Generation.}
\label{sec:2_1}

Subject-driven video generation preserves a reference subject's identity while following text prompts for new scenes and actions. Phantom~\cite{liu2025phantom} supports single- and multi-subject synthesis through cross-modal alignment, and VACE~\cite{jiang2025vace} unifies reference-based generation with video editing. SkyReels-A2~\cite{fei2025skyreelsa2} composes arbitrary visual elements into videos, HunyuanCustom~\cite{hu2025hunyuancustom} supports image, audio, video, and text conditions, BindWeave~\cite{li2025bindweave} grounds multiple subjects in complex prompts, and Kaleido~\cite{zhang2025kaleido} strengthens multi-reference integration.

Other methods target identity fidelity and reference disentanglement. MAGREF~\cite{deng2025magref} uses masked guidance to reduce subject entanglement and copy-paste artifacts, while Tora2~\cite{zhang2025tora2} jointly controls subject appearance and motion trajectories. Lynx~\cite{sang2025lynx} combines identity and reference adapters for fine-grained personalization, Saber~\cite{zhou2025saber} learns reference conditioning from masked video frames with spatial augmentation, RefAlign~\cite{wang2026refalign} aligns reference features with pretrained visual representations, and AnyID~\cite{wang2026anyid} unifies heterogeneous references with attribute-level control.

These methods improve reference conditioning, but subject appearance, motion, and text are still optimized jointly. This dilutes subject-consistency supervision, increases video training cost, and underexploits large-scale image data.

\paragraph{Generation Ability Transfer from Image to Video.}
\label{sec:2_2}

Image-to-video transfer reuses image-domain adaptation while preserving a video model's temporal prior. Still-Moving~\cite{chefer2024stillmoving} trains spatial adapters on repeated images and removes a temporary motion adapter at inference to restore the motion prior. LayerFlow~\cite{ji2025layerflow} separates motion and content LoRAs but mixes layered images with copy-pasted videos. CustomCrafter~\cite{wu2024customcrafter} suppresses subject adaptation early in denoising and restores it later, whereas JointTuner~\cite{chen2025jointtuner} jointly trains gated appearance and motion LoRAs with an appearance-independent temporal loss.

Other methods reduce reliance on video supervision. Kim et al.~\cite{kim2025zeroshot} learn identity from image pairs and preserve motion with arbitrary-video updates, reference-frame sampling, and image-token dropout. ViFeEdit~\cite{yu2026vifeedit} tunes spatial attention on images around a frozen 3D backbone, ViBe~\cite{wu2026vibe} uses two image-only Relay LoRA stages for modality adaptation and high-resolution synthesis, and FlowMimic~\cite{zhang2026flowmimic} warps image-edit pairs into synthetic video supervision while aligning modalities. VINCIE-NExT~\cite{qu2026vincienext} transfers image editing to video via in-context demonstrations and a video-to-image-to-image-to-video chain.

These methods transfer image adaptation to video but either rely on source-video motion or remain coupled with video objectives and shared parameters. S2V instead requires preserving motion without a reference video while learning subject conditioning from images, motivating motion-reference separation.

\paragraph{Motion Decoupling in Video Generation.}
\label{sec:2_3}
Preserving temporal dynamics during image-based adaptation requires accounting for the motion prior inherently embedded in video generation models, which learn rich knowledge of appearance, geometry, and temporal dynamics from large-scale video corpora~\cite{wan2025,kong2024hunyuanvideo}.
Many previous works attempt to extract motion priors~\cite{xiao2024moft,zhang2026motionadapter,shi2025det}, or use video generation as supervision~\cite{zhai2024mcm,janson2024towards,mou2025dimo} for other tasks, such as motion generation~\cite{janson2024towards,mou2025dimo}, motion transfer~\cite{xiao2024moft,zhang2026motionadapter,shi2025det,wang2024motioninversion,resslerantal2025dismo}, and 4D reconstruction~\cite{huang2025vivid4d,yao2025sv4d2}.

Other works explore decoupling motion from a shared model to independently control video content and movement.
Early UNet-based video generation models~\cite{guo2023animatediff,blattmann2023svd,blattmann2023align} use separate spatial and temporal blocks, making it straightforward to decouple motion control~\cite{zhao2023motiondirector,liu2025separate,qing2023higen,wei2023dreamvideo,huang2025videomage}. 
However, modern video generation models~\cite{wan2025} adopt DiT with 3D full attention, making different capabilities fully coupled at the parameter level. 
Disco-LoRA~\cite{xu2026discolora} and SMRABooth~\cite{xu2025smrabooth} explore decoupling in video customization by separately training motion LoRA and subject LoRA and directly combine them during inference. Yet, their motion LoRAs only learn to mimic a specific moving subject in a reference video without explicitly decoupling all motion information. 
Instead, ImVideoEdit~\cite{xu2026imvideoedit} and ViFeEdit~\cite{yu2026vifeedit} decouple appearance editing using additional inner-frame attention while freezing original backbones, achieving training video editors using only image pairs. However, they do not explicitly decouple motion control and rely on source video to provide a motion prior. Therefore they cannot handle S2V generation, where no reference video is available.


\begin{figure*}[ht]
    \centering
    \setlength{\abovecaptionskip}{-6pt}
    \input{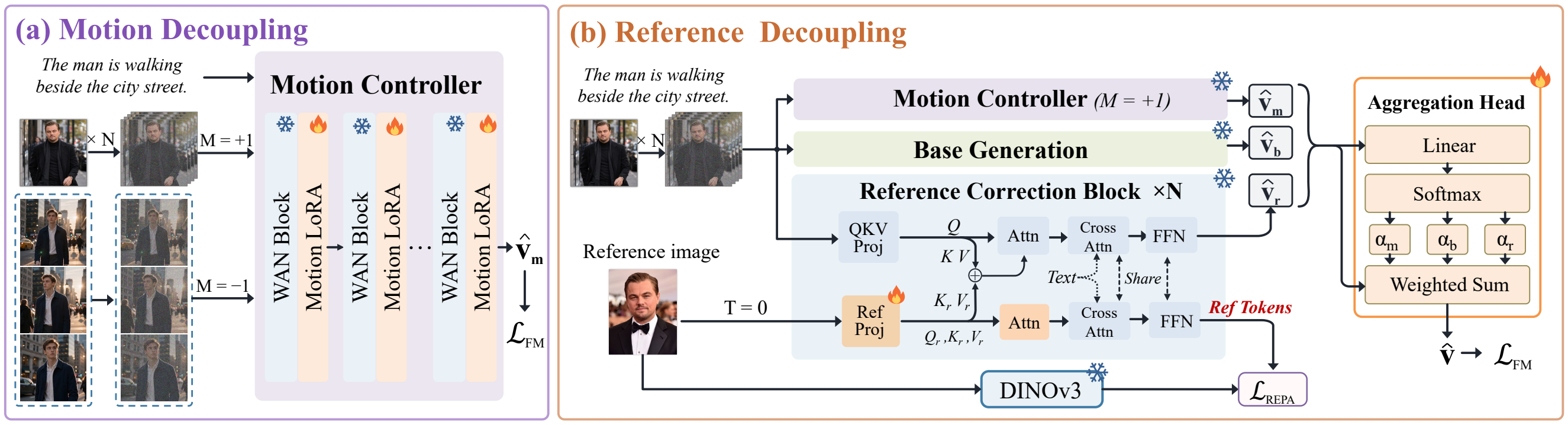}
    \caption{\textbf{Overview of DeSMo.} (a) Stage I trains the motion controller on repeated images and dynamic videos. $M$ denotes the LoRA scaling coefficient. (b) Stage II freezes the motion controller and base generation branches, and learns reference conditioning through an independent reference correction branch using image pairs. A learnable aggregation head fuses the predictions from all three branches.}
    \label{fig:overview}
    \vspace{-10pt}
\end{figure*}

\section{Preliminaries}
\label{sec:preliminaries}

The pretrained WAN text-to-video model~\cite{wan2025} uses a diffusion transformer (DiT)~\cite{peebles2023dit} as its backbone. A 3D variational autoencoder (VAE) maps a video $x$ to a latent $z_0=\mathcal{E}(x)$, which is patchified into spatiotemporal tokens. Each transformer block combines joint spatiotemporal self-attention, text cross-attention conditioned on a prompt $c$, and a feed-forward network (FFN), with timestep-dependent modulation. Three-dimensional rotary positional embeddings (RoPE)~\cite{su2021roformer} encode temporal and spatial coordinates. Attention queries, keys, and values are denoted by $Q$, $K$, and $V$, with head dimension $d$, and the final output projection is denoted by $W_{\mathrm{out}}$.

To train this architecture, the backbone is optimized with a flow-matching objective~\cite{liu2022rectified, lipman2022flow}. Under a data-to-noise time convention, the interpolation between a clean latent $z_0$ and Gaussian noise $\epsilon\sim\mathcal{N}(0,I)$ is defined as
\begin{equation}\label{eq:1}
\begin{aligned}
z_t &= (1-t)z_0+t\epsilon, \qquad t\in[0,1],\\
v^\star &= \frac{\mathrm{d}z_t}{\mathrm{d}t}=\epsilon-z_0.
\end{aligned}
\end{equation}
The model predicts the velocity $v_\theta(z_t,t,c)$ by minimizing
\begin{equation}\label{eq:2}
\mathcal{L}_{\mathrm{FM}}=\mathbb{E}\,\big\lVert v_\theta(z_t,t,c)-v^\star\big\rVert_2^2,
\end{equation}
where the expectation is over training examples, noise, and timesteps, and the squared error is averaged over latent elements. During training, timesteps are sampled from a logit-normal distribution~\cite{esser2024sd3}. At inference, the learned velocity is integrated from noise at $t=1$ toward data at $t=0$, and the VAE decoder maps the resulting latent to a video. The explicit timestep argument is omitted in subsequent velocity expressions when it is clear from context.


\section{Method}
\label{sec:method}

The flow-matching objective in video generation (Sec.~\ref{sec:preliminaries}) couples multi-aspect supervision on motion generation, appearance, text alignment, consistency, etc., into a general MSE. Such an objective is simple and effective, yet not precise or efficient enough for the S2V fine-tuning task. Here, DeSMo introduces three complementary components: a \textbf{Motion Controller} (Sec.~\ref{sec:4_2}), a \textbf{Reference Correction} branch, and a \textbf{Base Generation} branch (Sec.~\ref{sec:4_3}). These components enable focused training while preserving the pretrained model's general generation capabilities. Their predictions are then aggregated in the final prediction (Sec.~\ref{sec:4_4}).

\subsection{Stage I: Motion Decoupling}
\label{sec:4_2}

We first decouple motion generation and control to leave reference learning focused on intra-frame consistency. As illustrated in Fig.~\ref{fig:overview}(a), we train a motion controller to decouple motion by alternately using static videos composed of repeated copies of frames and normal T2V training videos. We inject LoRA~\cite{hu2021lora} into the original DiT blocks and switch between dynamic and static generation by adjusting the LoRA scale $M$, with $M=+1$ for static clips and $M=-1$ for dynamic videos. During training, we sample dynamic videos with probability $0.25$, using the flow-matching loss:
\begin{equation}\label{eq:3}
\mathcal{L}_{\mathrm{Stage\,I}}
=
\mathbb{E}\!\left[
\left\lVert
\hat v_m(z_t,c;M(x))-v^\star
\right\rVert_2^2
\right].
\end{equation}

\subsection{Stage II: Reference Decoupling}
\label{sec:4_3}
\label{sec:4_4}
\label{sec:4_6}

After decoupling motion-related capabilities, we attempt to train an S2V generator. As the motion controller can switch between dynamic and static generation, we can unlock the potential of image data, which has a broader range of real data sources, higher quality, and greater diversity. We initially use image data only to better isolate motion-related signals and explore the upper limit of image data. A naive way is to directly train another adapter (e.g., LoRA) on top of the motion controller. In this configuration, both adapters act within the same branch. We include this design as variant (d) in Table~\ref{tab:ablation_decoupling} to test how stacking the adapters affects subject consistency and motion at $M=-1$. This motivates us to train a totally independent reference correction branch, adding its output to the motion controller's output only at the final output stage.

A long-standing bottleneck in S2V training is the copy-paste problem and the loss of existing video capabilities, such as text alignment. We attribute this to S2V usually requiring a different prompt template from T2V and additional reference image inputs, which interrupt the original model's distribution and thus affect the denoising trajectory. As described in Sec.~\ref{sec:introduction}, the video generator should already know how to generate appearance according to the text condition and propagate it with motion over time. Reference could be learned only as a modification or correction to the original generation. Therefore, we introduce an additional base generation branch, implemented with a frozen copy of the original DiT, to provide a basic denoising pathway (Fig.~\ref{fig:velocity}(c)).

The full Stage II framework is illustrated in Fig.~\ref{fig:overview}(b). We take the VAE-encoded reference image as an additional input to reference attention, with Ref LoRA adapting only its tokens. Noisy latent tokens attend to both streams, while reference tokens attend only within their own stream. Both streams then pass through the shared frozen text cross-attention and FFN. For a reference token at $(h,w)$, we assign 3D RoPE coordinates $(-1,H_v+h,W_v+w)$, where $H_v$ and $W_v$ are the height and width of the video token grid.

We apply a learnable aggregator to compute a weighted sum of branch predictions at the token level. As shown in Fig.~\ref{fig:overview}(b), a linear layer $\mathcal{F}_\phi$ maps the predictions to logits, and softmax produces normalized weights:
\begin{equation}\label{eq:6}
\boldsymbol{\alpha}=\operatorname{softmax}\!\big(\mathcal{F}_\phi(\hat v_m,\hat v_b,\hat v_r)\big),
\end{equation}
where $\hat v_m$, $\hat v_b$, and $\hat v_r$ denote the velocity predictions from the motion controller, base generation, and reference correction branch. The final velocity is
\begin{equation}\label{eq:7}
\hat v(z_t,c,r;M)=\alpha_m\odot\hat v_m+\alpha_b\odot\hat v_b+\alpha_r\odot\hat v_r.
\end{equation}

Following RefAlign~\cite{wang2026refalign}, we apply a REPA~\cite{yu2024repa} loss to align only reference tokens with DINOv3-L~\cite{simeoni2025dinov3} features extracted from the reference image. This supervision helps preserve subject-specific visual information in the reference correction branch.

\subsection{Classifier-Free Guidance}
\label{sec:4_5}

At inference, we set $M=-1$ to recover dynamic video generation and apply image and text guidance following InstructPix2Pix~\cite{brooks2022instructpix2pix}. For the same noisy latent and timestep, let $\hat v_u$, $\hat v_I$, and $\hat v_{IT}$ denote the fused unconditional, image-only, and image-and-text velocity predictions, respectively. The guided velocity is
\begin{equation}\label{eq:8}
\hat v_{\mathrm{cfg}}=\hat v_u+\omega_I(\hat v_I-\hat v_u)+\omega_T(\hat v_{IT}-\hat v_I),
\end{equation}
where $\omega_I$ and $\omega_T$ control image and text guidance, respectively. We compute text-unconditional predictions using an empty or negative prompt and image-unconditional predictions by replacing the reference correction prediction with the base generation prediction.

\section{Experiments}
\label{sec:experiments}

In this section, we evaluate DeSMo's effectiveness in learning reference conditioning from image pairs. We first assess the Stage~I motion controller's ability to control motion while preserving pretrained motion capabilities (Sec.~\ref{sec:5_1}). We then evaluate DeSMo's ability to preserve the reference subject on OpenS2V-Eval~\cite{yuan2025opens2v} under image-only training and subsequent Video SFT in Stage~II (Sec.~\ref{sec:5_2}).

\subsection{Motion Controller}
\label{sec:5_1}

\paragraph{Training and dataset.}
\label{sec:stage1_training}

We train the motion controller using LoRA of rank 4 on 1{,}600 images sampled from JourneyDB~\cite{sun2023journeydb} and 400 videos randomly sampled from OpenVid~\cite{nan2024openvid}, with 81 frames per clip. Training runs for 44{,}000 steps at a resolution of 512 on eight NVIDIA A100-80GB GPUs with a batch size of 8 and bf16 precision, using AdamW~\cite{loshchilov2017adamw} with 500 warm-up steps followed by a constant learning rate of $1\times10^{-4}$, gradient norm clipping at 0.5, and text-condition dropout of 0.15.


\paragraph{Evaluation and results.}
\label{sec:stage1_evaluation}
\label{sec:stage1_results}

\begin{figure}[!tbp]
    \centering
    \setlength{\abovecaptionskip}{3pt}
    \includegraphics[width=\linewidth]{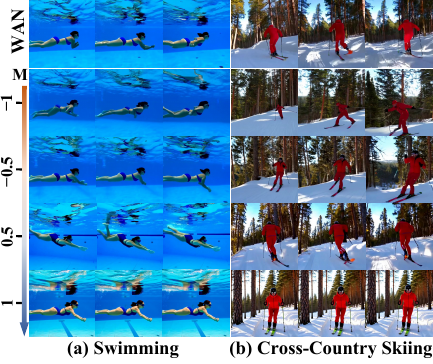}
    \caption{Stage~I motion control on (a) swimming and (b) cross-country skiing. Each row shows three temporally ordered frames from left to right.}
    \label{fig:stage_one}
    \vspace{-12pt}
\end{figure}

We use 100 held-out text prompts from OpenVid~\cite{nan2024openvid} to evaluate the motion smoothness and amplitude controlled by the motion controller at different LoRA scales $M$.  Both metrics are computed following the procedures used in OpenS2V-Eval~\cite{yuan2025opens2v}. As shown in Table~\ref{tab:stage1_motion_sweep}, the model's motion capability gradually returns to its original level as $M$ approaches $-1$. Figure~\ref{fig:stage_one} further shows that the motion controller learns to decrease motion approximately monotonically as $M$ increases.

\begin{figure*}[!t]
    \centering
    \setlength{\abovecaptionskip}{-5pt}
    \input{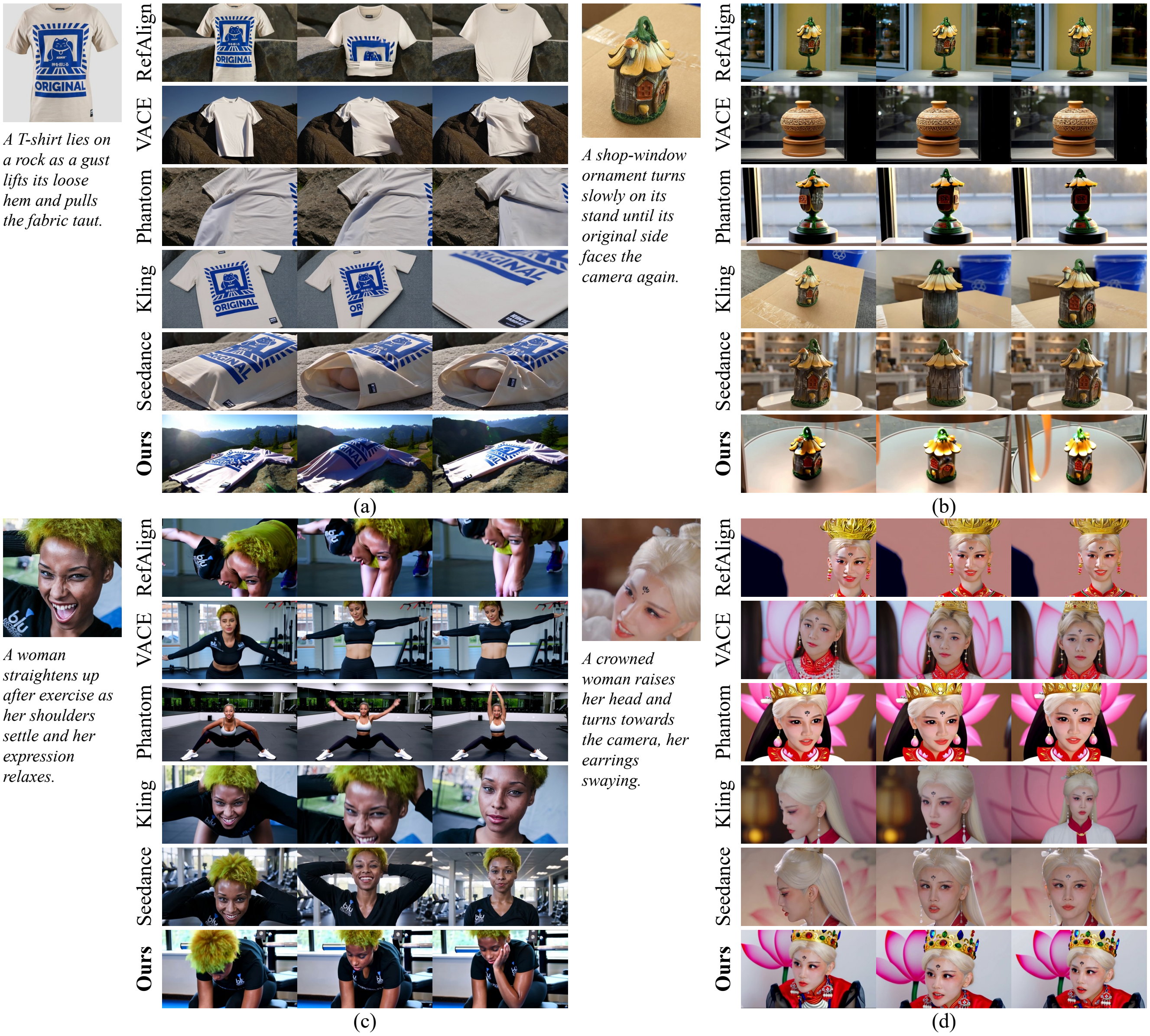}
    \caption{Qualitative comparison of DeSMo with RefAlign~\cite{wang2026refalign}, VACE~\cite{jiang2025vace}, Phantom~\cite{liu2025phantom}, Kling~\cite{klingai2026kling4flash}, and Seedance~\cite{seedance2026seedance20advancingvideo} on reference-to-video generation. RefAlign exhibits a pronounced copy-paste tendency, often retaining the reference pose and composition despite prompts requesting substantial changes.}
    \label{fig:qualitative}
    \vspace{-12pt}
\end{figure*}

\begin{table}[!htb]
    \vspace*{5pt}
    \centering
    \small
    \setlength{\tabcolsep}{7pt}
    \renewcommand{\arraystretch}{1.0}
    \setlength{\belowcaptionskip}{-4pt}
    \setlength{\abovecaptionskip}{0pt}
    \caption{\textbf{Motion control across LoRA scales.} Scores are means over 100 held-out prompts multiplied by 100;}
    \label{tab:stage1_motion_sweep}
    \begin{tabular}{lcc}
        \toprule
        \rowcolor{resultblue}
        \multicolumn{1}{c}{\boldmath$M$} & \mbox{\textbf{MotionAmp}$\uparrow$} & \mbox{\textbf{MotionSmooth}$\uparrow$} \\
        \midrule
        Wan2.1-1.3B & 76.03 & 91.06 \\
        \midrule
        \multicolumn{1}{c}{$+1$} & 15.53 & \textbf{98.71} \\
        \multicolumn{1}{c}{$+0.5$} & 57.53 & 93.14 \\
        \multicolumn{1}{c}{$-0.5$} & 79.07 & 91.22 \\
        \multicolumn{1}{c}{$-1$} & \textbf{86.81} & 91.32 \\
        \bottomrule
    \end{tabular}
    \vspace{-8pt}
\end{table}

\begin{table*}[!tp]
\centering
\footnotesize
\setlength{\tabcolsep}{2.5pt}
\setlength{\abovecaptionskip}{2pt}
\setlength{\belowcaptionskip}{-2pt}
\renewcommand{\arraystretch}{1.2}
\newcommand{\metrichead}[1]{\multicolumn{1}{c}{\bfseries\boldmath #1}}
\caption{\textbf{Quantitative comparison on the 90-case Single-Domain split of OpenS2V-Eval.} Methods are grouped by backbone size (14B and 1.3B). Shaded rows denote the two DeSMo variants. Bold and underlined values indicate the best and second-best results within each group, respectively.}
\label{tab:experiment_quality}
\resizebox{\textwidth}{!}{%
\begin{tabular}{@{}clccccccc@{}}
\toprule
\metrichead{Params.} & \textbf{Method} & \metrichead{NexusScore $\uparrow$} & \metrichead{GMEScore $\uparrow$} & \metrichead{MotionAmp $\uparrow$} & \metrichead{MotionSmooth $\uparrow$} & \metrichead{FaceSim $\uparrow$} & \metrichead{CLIP-I $\uparrow$} & \metrichead{DINO-I $\uparrow$} \\
\midrule
\multirow{4}{*}{14B} & VACE \cite{jiang2025vace} & \underline{47.14} & 67.10 & 26.10 & 94.49 & 50.75 & \textbf{0.7155} & \underline{0.3973} \\
 & Phantom \cite{liu2025phantom} & 32.57 & \textbf{69.98} & \underline{27.64} & \underline{94.54} & \underline{55.32} & 0.6704 & 0.2874 \\
 & RefAlign \cite{wang2026refalign} & 40.46 & \underline{69.18} & 24.93 & \textbf{97.44} & \textbf{57.14} & \underline{0.6998} & 0.3496 \\
 & BindWeave \cite{li2025bindweave} & \textbf{51.24} & 61.95 & \textbf{32.98} & 86.67 & 41.87 & 0.6928 & \textbf{0.4054} \\
\midrule
\multirow{5.5}{*}{1.3B} & VACE \cite{jiang2025vace} & 39.06 & 70.13 & 26.33 & 96.55 & 22.45 & 0.6402 & 0.2943 \\
 & Phantom \cite{liu2025phantom} & 32.65 & 68.82 & 24.73 & 94.85 & 42.05 & 0.6851 & 0.3139 \\
 & RefAlign \cite{wang2026refalign} & 43.09 & 67.53 & 30.27 & 94.83 & \textbf{60.98} & 0.6879 & 0.3467 \\
\cmidrule{2-9}
\rowcolor{resultblue}
\cellcolor{white} & \textbf{DeSMo (Ours)} & \underline{45.90} & \textbf{73.14} & \textbf{33.87} & \underline{97.18} & \underline{48.71} & \textbf{0.7196} & \textbf{0.3728} \\
\rowcolor{resultblue}
\cellcolor{white} & \textbf{Video SFT} & \textbf{46.22} & \underline{72.50} & \underline{33.41} & \textbf{97.34} & 48.38 & \underline{0.7174} & \underline{0.3705} \\
\bottomrule
\end{tabular}
}
\end{table*}

\subsection{Subject-to-Video Generation}
\label{sec:5_2}

\paragraph{Dataset.}
\label{sec:stage2_dataset}

We use a total of 1.4M reference--target image pairs from X2I~\cite{xiao2024omnigen}, UNO~\cite{wu2025uno}, UniPic3~\cite{wei2026skyworkunipic30unified}, and the image portion of RefVideo6M~\cite{zi2026refvideo6mreliablereferencebaseddataset}. We split samples with multiple reference images into single-reference pairs and retain only human-related reference images from UniPic3. Because X2I's synthesis process produces many erroneous outputs, we regenerate its target images using SenseNova-U1.5~\cite{sensenova2026u15model}. We use Gemma4-31B~\cite{gemma4} to standardize the different reference prompt formats across datasets. For video data, we use a high-quality subset of 1M videos from OpenS2V-5M~\cite{yuan2025opens2v}, obtained using its official sampling scripts. Dataset construction details and the Gemma4-31B prompt template are provided in Supp.~B.

\paragraph{Training.}
\label{sec:stage2_training}

We train the image-only model using LoRA of rank 128 at a resolution of 512 with 81 frames per clip for 170{,}000 optimization steps on 16 NVIDIA A100-80GB GPUs, with a batch size of 1 per GPU. We use AdamW ($\beta_1=0.9$, $\beta_2=0.999$, $\epsilon=10^{-8}$) with weight decay 0.02 and a constant learning rate of $1\times10^{-4}$ after 1{,}000 warm-up steps. During image-only training, we keep $M=+1$ and sample the image datasets with probabilities weighted by their sizes. For Video SFT, we fine-tune the image-only checkpoint for 25{,}000 additional optimization steps using video data under the same settings, with $M=-1$.

Although our framework uses three independent DiT branches in Stage~II, the motion controller and base generation branches require no gradient computation. Only 47M parameters are trainable in Stage~II and 1.5M in Stage~I. With carefully designed fused kernels and training infrastructure, our three-branch training is only 32\% slower than standard LoRA fine-tuning using the same training framework and hardware.

\paragraph{Evaluation and results.}
\label{sec:stage2_evaluation}
\label{sec:5_3}

During inference on the Single-Domain split of OpenS2V-Eval~\cite{yuan2025opens2v}, we set $M=-1$ and use text and image guidance scales of 3.5 and 2, respectively. Following the OpenS2V-Eval protocol, we assess subject similarity with NexusScore, FaceSim, CLIP-I~\cite{pmlr-v139-radford21a}, and DINO-I~\cite{oquab2024dinov2learningrobustvisual}, text alignment with GMEScore, and motion quality with MotionAmp and MotionSmooth.

Table~\ref{tab:experiment_quality} shows that our final image-only DeSMo model outperforms the compared 1.3B baselines on six of seven metrics, with clear gains in subject consistency and motion amplitude, while matching or exceeding 14B models with over $10\times$ as many parameters on several metrics. Video SFT yields small gains in NexusScore and MotionSmooth, while the image-only model scores higher on the other five metrics, indicating that image-only subject learning already produces a high-performing subject-to-video model; Sec.~\ref{sec:ablation_data_composition} provides further comparisons. RefAlign's high FaceSim partly reflects severe reference copying (Fig.~\ref{fig:qualitative}(d) and Supp.~A). MotionAmp in Tables~\ref{tab:stage1_motion_sweep} and~\ref{tab:experiment_quality} uses different test sets: Stage~I emphasizes large-motion prompts to test motion control. Figure~\ref{fig:qualitative} further highlights RefAlign's disappearing T-shirt print and nearly fixed ornament viewpoint, and Phantom's squat instead of the requested straightening motion; DeSMo better preserves subject details while following the requested actions. Even when compared with highly capable models such as Kling 4.0 Flash~\cite{klingai2026kling4flash} and Seedance 2.0 Mini~\cite{seedance2026seedance20advancingvideo}, DeSMo achieves comparable subject preservation in these qualitative examples. All three models retain the blue T-shirt graphic as the fabric deforms and preserve the ornament's flower-shaped roof across viewpoint changes. The extent of the requested motion varies across methods, with Kling and Seedance showing a more pronounced turn toward the camera in (d). Additional qualitative results are provided in Supp.~A.



\section{Ablation Studies}
\label{sec:ablation}
\label{sec:5_4}

In this section, we examine design choices in our framework. We study the necessity of decoupling (Sec.~\ref{sec:ablation_decoupling}), the temporal dimension of image supervision (Sec.~\ref{sec:ablation_temporal}), prediction aggregation (Sec.~\ref{sec:ablation_aggregation}), and data composition (Sec.~\ref{sec:ablation_data_composition}). All experiments follow the training and evaluation settings in Sec.~\ref{sec:experiments}, unless otherwise specified. All ablations use the final image-only DeSMo model as the full-model reference, with scores copied from Table~\ref{tab:experiment_quality}.

\subsection{Necessity of Decoupling}
\label{sec:ablation_decoupling}

Our design starts from the premise that image pairs can teach subject correspondence without requiring the video model to relearn motion. The motion controller accommodates static targets, while the base generation branch preserves an independent generation pathway. Table~\ref{tab:ablation_decoupling} compares five configurations. Starting from full DeSMo (e), we remove the motion controller (a), the base generation branch (b), both (c) (directly train a reference LoRA) or (d) stacked reference LoRA, which trains reference LoRA directly on top of the motion controller. Comparing (d) with (e) tests whether learning reference conditioning in a separate branch helps preserve subject appearance and motion.
Without the controller, nearly static outputs score highly on smoothness. Removing the base branch weakens subject consistency and text alignment. Full DeSMo achieves better subject consistency and greater motion amplitude than stacked LoRA.


\begin{table}[!htb]
\centering
\small
\setlength{\tabcolsep}{1.5pt}
\setlength{\abovecaptionskip}{2pt}
\setlength{\belowcaptionskip}{-2pt}
\renewcommand{\arraystretch}{1.1}

\caption{\textbf{Necessity of decoupling.} All variants reduce subject consistency.}
\label{tab:ablation_decoupling}
\resizebox{\linewidth}{!}{%
\begin{tabular}{@{}l*{7}{c}@{}}
\toprule
 & \multicolumn{1}{c}{\mbox{\textbf{Nexus.}$\uparrow$}} & \multicolumn{1}{c}{\mbox{\textbf{GME.}$\uparrow$}} & \multicolumn{1}{c}{\mbox{\textbf{Amp.}$\uparrow$}} & \multicolumn{1}{c}{\mbox{\textbf{Smooth}$\uparrow$}} & \multicolumn{1}{c}{\mbox{\textbf{FaceSim}$\uparrow$}} & \multicolumn{1}{c}{\mbox{\textbf{CLIP-I}$\uparrow$}} & \multicolumn{1}{c}{\mbox{\textbf{DINO-I}$\uparrow$}} \\
\midrule
(a) without motion controller & 42.95 & 65.80 & 8.93 & 99.25 & 45.22 & \textbf{0.7233} & 0.3704 \\
(b) without frozen DiT & 41.62 & 69.49 & 31.91 & 94.06 & 44.36 & 0.7006 & 0.3657 \\
(c) without both & 38.17 & 62.73 & 7.30 & \textbf{99.72} & 40.25 & 0.7048 & 0.3683 \\
(d) stacked reference LoRA & 37.53 & 64.29 & 30.06 & 96.81 & 40.11 & 0.7014 & 0.3690 \\
\rowcolor{resultblue}
\textbf{(e) DeSMo (full)} & \textbf{45.90} & \textbf{73.14} & \textbf{33.87} & 97.18 & \textbf{48.71} & 0.7196 & \textbf{0.3728} \\
\bottomrule
\end{tabular}
}
\end{table}

\subsection{Preserving the Temporal Dimension}
\label{sec:ablation_temporal}

Previous works use single-frame image supervision for content learning in Disco-LoRA~\cite{xu2026discolora} and for editing in ViFeEdit~\cite{yu2026vifeedit}. Here we verify the necessity of keeping the temporal dimension by comparing single image targets with duplicated frames (Table~\ref{tab:ablation_static}). DeSMo duplicates each target image before VAE encoding to form a static clip. The single image variant replaces frame duplication with single-image supervision in both stages, while retaining video training at $M=-1$ in Stage~I. Duplicated frames yield better motion preservation and subject consistency than single-image supervision. We attribute this advantage to the 3D causal convolutions in Wan's video VAE~\cite{wan2025}: identical frames can yield different latent tokens because their causal temporal contexts differ. Duplicating frames retains this causal structure in the video latent sequence, whereas single-image training omits the corresponding temporal dependencies.


\begin{table}[!h]
\centering
\footnotesize
\setlength{\tabcolsep}{1pt}
\setlength{\abovecaptionskip}{2pt}
\setlength{\belowcaptionskip}{-2pt}
\renewcommand{\arraystretch}{1.1}
\caption{\textbf{Effect of temporal dimension in image supervision.} Duplicated-frame supervision improves motion preservation and subject consistency over single-image supervision.}
\label{tab:ablation_static}
\resizebox{\linewidth}{!}{%
\begin{tabular}{@{}l*{7}{c}@{}}
\toprule
\textbf{Variant} & \multicolumn{1}{c}{\mbox{\textbf{Nexus.}$\uparrow$}} & \multicolumn{1}{c}{\mbox{\textbf{GME.}$\uparrow$}} & \multicolumn{1}{c}{\mbox{\textbf{Amp.}$\uparrow$}} & \multicolumn{1}{c}{\mbox{\textbf{Smooth}$\uparrow$}} & \multicolumn{1}{c}{\mbox{\textbf{FaceSim}$\uparrow$}} & \multicolumn{1}{c}{\mbox{\textbf{CLIP-I}$\uparrow$}} & \multicolumn{1}{c}{\mbox{\textbf{DINO-I}$\uparrow$}} \\
\midrule
single image & 35.28 & 67.90 & 27.53 & 95.77 & 33.69 & 0.6804 & 0.2995 \\
\rowcolor{resultblue}
\textbf{duplicated frames} & \textbf{45.90} & \textbf{73.14} & \textbf{33.87} & \textbf{97.18} & \textbf{48.71} & \textbf{0.7196} & \textbf{0.3728} \\
\bottomrule
\end{tabular}
}
\end{table}

\subsection{Aggregation}
\label{sec:ablation_aggregation}

We treat reference learning as a correction to the base generation, and therefore compare our learnable weighted sum with direct addition of the three branch predictions (Table~\ref{tab:ablation_aggregation}). The learnable weighted sum improves subject consistency and motion amplitude, while direct addition has a slightly higher MotionSmooth score (97.30 vs. 97.18). This aligns with our motivation to decouple different capabilities and learn reference conditioning as a correction to the base generation.


\begin{table}[!htb]
\centering
\footnotesize
\setlength{\tabcolsep}{1.5pt}
\setlength{\abovecaptionskip}{2pt}
\setlength{\belowcaptionskip}{-2pt}
\renewcommand{\arraystretch}{1.1}
\caption{\textbf{Effect of prediction aggregation.} Learnable weighted aggregation improves subject consistency and motion amplitude over direct addition.}
\label{tab:ablation_aggregation}
\resizebox{\linewidth}{!}{%
\begin{tabular}{@{}l*{7}{c}@{}}
\toprule
\textbf{Variant} & \multicolumn{1}{c}{\mbox{\textbf{Nexus.}$\uparrow$}} & \multicolumn{1}{c}{\mbox{\textbf{GME.}$\uparrow$}} & \multicolumn{1}{c}{\mbox{\textbf{Amp.}$\uparrow$}} & \multicolumn{1}{c}{\mbox{\textbf{Smooth}$\uparrow$}} & \multicolumn{1}{c}{\mbox{\textbf{FaceSim}$\uparrow$}} & \multicolumn{1}{c}{\mbox{\textbf{CLIP-I}$\uparrow$}} & \multicolumn{1}{c}{\mbox{\textbf{DINO-I}$\uparrow$}} \\
\midrule
Direct addition & 44.58 & 72.43 & 32.94 & \textbf{97.30} & 46.02 & 0.7125 & 0.3661 \\
\rowcolor{resultblue}
\textbf{DeSMo (full)} & \textbf{45.90} & \textbf{73.14} & \textbf{33.87} & 97.18 & \textbf{48.71} & \textbf{0.7196} & \textbf{0.3728} \\
\bottomrule
\end{tabular}
}
\end{table}

\subsection{Data Composition}
\label{sec:ablation_data_composition}

We compare the image-only model, its Video SFT variant, and joint image--video training at image:video sampling ratios of $1{:}1$, $2{:}1$, $3{:}1$, and $4{:}1$ (Table~\ref{tab:ablation_data_composition}). Joint training uses $M=+1$ for image pairs and $M=-1$ for video pairs, with the same total number of training steps and configuration as the image-only model (Sec.~\ref{sec:stage2_training}). This comparison separates the contribution of sequential video fine-tuning from that of mixing image and video supervision during subject learning. Image-only yields the highest GMEScore, FaceSim, and CLIP-I among these settings. Without the motion controller, the model generates nearly static videos, resulting in very high motion smoothness. Mixed-data pretraining does not improve performance and instead harms consistency, most likely due to the quality gap between open-source S2V video data and image data.


\begin{table}[!h]
\centering
\scriptsize
\setlength{\tabcolsep}{3pt}
\setlength{\abovecaptionskip}{2pt}
\setlength{\belowcaptionskip}{-2pt}
\renewcommand{\arraystretch}{1.12}
\caption{\textbf{Effect of training data composition.} Image-only training achieves better overall performance than joint image--video training, while Video SFT provides only marginal gains.}
\label{tab:ablation_data_composition}

\resizebox{\columnwidth}{!}{
\begin{tabular}{@{}lcccccccc@{}}
\toprule
\textbf{Train} & \textbf{Img:Vid} & \textbf{Nexus.}$\uparrow$ & \textbf{GME.}$\uparrow$ & \textbf{Amp.}$\uparrow$ & \textbf{Smooth}$\uparrow$ & \textbf{FaceSim}$\uparrow$ & \textbf{CLIP-I}$\uparrow$ & \textbf{DINO-I}$\uparrow$ \\
\midrule
\textbf{Image-only} & $1{:}0$ & 45.90 & \textbf{73.14} & 33.87 & 97.18 & \textbf{48.71} & \textbf{0.7196} & 0.3728 \\
Video SFT & $0{:}1$ & \textbf{46.22} & 72.50 & 33.41 & 97.34 & 48.38 & 0.7174 & 0.3705 \\
\midrule
\multirow{4}{*}{Joint train}
& $1{:}1$ & 44.57 & 70.16 & \textbf{33.91} & \textbf{97.47} & 46.80 & 0.7106 & 0.3648 \\
& $2{:}1$ & 44.92 & 72.65 & 33.76 & 97.21 & 47.52 & 0.7118 & 0.3691 \\
& $3{:}1$ & 45.43 & 72.46 & 33.45 & 97.06 & 47.91 & 0.7182 & \textbf{0.3752} \\
& $4{:}1$ & 45.57 & 72.88 & 33.70 & 97.11 & 48.37 & 0.7153 & 0.3701 \\
\bottomrule
\end{tabular}
}
\end{table}


\section{Conclusion}
\label{sec:conclusion}

We presented \textbf{DeSMo}, an S2V framework that learns reference conditioning from large-scale image pairs while preserving pretrained motion generation capabilities. Our central insight is that image pairs provide supervision for subject correspondence across visual transformations, complementing the temporal prior already captured by a pretrained video model. By decoupling reference conditioning from motion control through independent computation paths and learnable prediction fusion, DeSMo enables subject adaptation from image pairs without paired target videos. Experiments on the Single-Domain split of OpenS2V-Eval demonstrate that DeSMo, built on Wan2.1-1.3B, outperforms the evaluated 1.3B baselines on six of seven metrics. These results support image-pair supervision as an effective means of acquiring reference conditioning while retaining dynamic generation capabilities. Our current evaluation focuses on a 1.3B backbone with single-reference-image conditioning. Future work will investigate scaling to larger video models, incorporating multiple reference images, and extending the framework to video editing.

\section*{LLM Usage Statement}
\label{sec:llm_usage}

In this work, we used generative AI tools to prepare training data, including regenerating X2I target images with SenseNova-U1.5~\cite{sensenova2026u15model} and standardizing reference-conditioning prompts with Gemma4-31B~\cite{gemma4}, as described in Sec.~\ref{sec:stage2_dataset}. We also used OpenAI's ChatGPT and Codex to assist in generating portions of the training code, inference code, and baseline inference programs. AI assistance with research code was limited to implementation support. The research motivation, methodological design, evaluation methodology, and conclusions were independently developed by the authors.

Additionally, we used these tools to assist with manuscript drafting and revision, polish the writing, correct grammatical errors, and format references. We take full responsibility for checking all AI-assisted work and for the final content of this paper, including its text, scientific claims, code, and artifacts produced with the assistance of generative AI.

{
    \small

}

\clearpage
\maketitlesupplementary
\setcounter{figure}{0}
\setcounter{table}{0}
\renewcommand*{\theHfigure}{supp.\arabic{figure}}
\renewcommand*{\theHtable}{supp.\arabic{table}}
\appendix
\section{Qualitative Comparisons}
\label{sec:supp_more_comparisons}
\label{sec:supp_opens2v_qualitative}

\begin{figure*}[p]
\centering
\includegraphics[page=1,width=\textwidth]{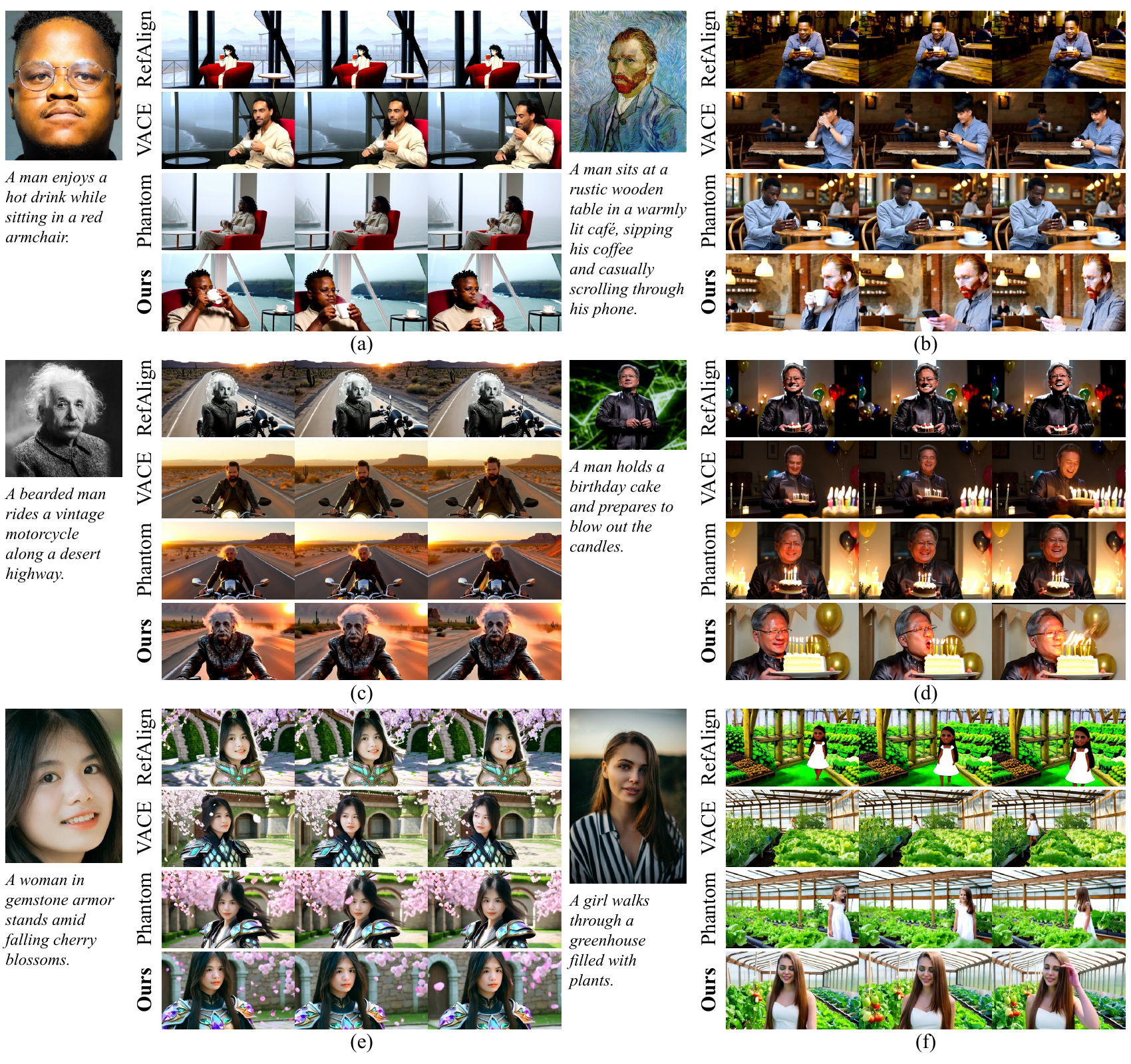}
\caption{Additional qualitative comparisons with RefAlign, VACE, Phantom, and Ours.}
\label{fig:supp_additional_01}
\label{fig:supp_more_comparisons}
\end{figure*}

Figures~\ref{fig:supp_additional_01} and~\ref{fig:supp_additional_02} present additional qualitative comparisons of DeSMo with the 1.3B versions of VACE~\cite{jiang2025vace}, Phantom~\cite{liu2025phantom}, and RefAlign~\cite{wang2026refalign}, covering human activities and object interactions.

The baselines are run with their default configurations.

DeSMo achieves strong subject fidelity and prompt responsiveness. Facial features, hairstyles, and accessories remain recognizable, while characteristic object shapes, colors, and surface patterns are preserved across the displayed frames. DeSMo accommodates changes in pose, activity, and scene while maintaining the details that identify the reference subject. This balance between subject consistency and action response agrees with the main paper's findings and our design that separates reference correction from motion generation.

In contrast, the qualitative results reveal a pronounced copy-paste (CP) tendency in RefAlign. It closely reproduces the reference pose and composition despite prompts requesting a different activity. Such copying can yield high facial or reference similarity while limiting meaningful posture changes and action response. DeSMo better balances subject preservation with the requested changes, allowing the subject to depart from the reference pose while retaining its defining appearance.

\begin{figure*}[p]
\centering
\includegraphics[page=2,width=\textwidth]{fig/add_res_Compact_Final.pdf}
\caption{Additional qualitative comparisons with RefAlign, VACE, Phantom, and Ours.}
\label{fig:supp_additional_02}
\end{figure*}

\section{Training Data and Prompt Standardization}
\label{sec:supp_data}

This section details the data preparation pipeline for Stage~II, including image data sources and single-reference pair construction (Sec.~\ref{sec:supp_image_data}), X2I target regeneration (Sec.~\ref{sec:supp_x2i_regeneration}), prompt standardization (Sec.~\ref{sec:supp_gemma_template}), and video subset construction (Sec.~\ref{sec:supp_video_data}).

\subsection{Image Data and Single-Reference Pairs}
\label{sec:supp_image_data}

For image-only training, we use 1.4M reference--target image pairs from X2I~\cite{xiao2024omnigen}, UNO~\cite{wu2025uno}, UniPic3~\cite{wei2026skyworkunipic30unified}, and the image portion of RefVideo6M~\cite{zi2026refvideo6mreliablereferencebaseddataset}. We split multi-reference samples into pairs containing one reference and one target image. For UniPic3, we keep only human-related references. Across all datasets, the shorter side of the reference subject's bounding box must exceed 64 pixels. Sources are sampled in proportion to their sizes.

\begin{table}[b]
    \centering
    \caption{Image training sources, processing, and retained pair counts.}
    \label{tab:supp_image_data}
    \begin{tabular}{@{}lp{0.42\linewidth}r@{}}
        \toprule
        \textbf{Source} & \textbf{Processing} & \shortstack[r]{\textbf{Retained}\\\textbf{pairs}} \\
        \midrule
        X2I~\cite{xiao2024omnigen} & \raggedright Regenerate targets with SenseNova-U1.5~\cite{sensenova2026u15model}. & 200{,}841 \\
        UNO~\cite{wu2025uno} & \raggedright Split multi-reference samples into single-reference pairs. & 357{,}691 \\
        UniPic3~\cite{wei2026skyworkunipic30unified} & \raggedright Keep human-related references; form single-reference pairs. & 77{,}206 \\
        RefVideo6M~\cite{zi2026refvideo6mreliablereferencebaseddataset} & \raggedright Use the image subset; form single-reference pairs. & 783{,}591 \\
        \midrule
        Total & & 1{,}419{,}329 \\
        \bottomrule
    \end{tabular}
\end{table}

\subsection{X2I Target Regeneration}
\label{sec:supp_x2i_regeneration}

We regenerate X2I target images with SenseNova-U1.5-8B-MoT~\cite{sensenova2026u15model}, using its official inference settings and the original prompts and reference images provided by the dataset. The resulting target images are paired with their reference images for subject learning.

\subsection{Gemma4-31B Prompt Template}
\label{sec:supp_gemma_template}

We use Gemma4-31B~\cite{gemma4} to standardize reference-conditioning prompts across image datasets. The template below unifies the format of subject references while preserving the descriptive content of the original prompts.

\textbf{Inputs:} Reference image \texttt{<reference>}, target image \texttt{<target>}, and original prompt \texttt{<prompt>}.

\textbf{Instruction:} Rewrite the original prompt for generating the target image with the selected reference subject. Begin with \texttt{The <subject> is from </image>.} Replace \texttt{<subject>} with a brief noun phrase identifying the subject. Use \texttt{the <subject>} for all subsequent mentions. Preserve the original prompt's descriptive content and meaning. Remove dataset-specific tokens and standardize reference formatting; do not add, omit, or infer descriptive details. Return only the rewritten prompt.

\subsection{Video Subset Construction}
\label{sec:supp_video_data}

For Video SFT and the joint image--video experiments, we use a high-quality subset of 1M videos from OpenS2V-5M~\cite{yuan2025opens2v}, following its official filtering settings. Each video is conditioned on a single reference image.


\begin{thebibliography}{69}
\providecommand{\natexlab}[1]{#1}
\providecommand{\url}[1]{\texttt{#1}}
\expandafter\ifx\csname urlstyle\endcsname\relax
  \providecommand{\doi}[1]{doi: #1}\else
  \providecommand{\doi}{doi: \begingroup \urlstyle{rm}\Url}\fi

\bibitem[Blattmann et~al.(2023{\natexlab{a}})Blattmann, Dockhorn, Kulal,
  Mendelevitch, Kilian, Lorenz, Levi, English, Voleti, Letts,
  et~al.]{blattmann2023svd}
Andreas Blattmann, Tim Dockhorn, Sumith Kulal, Daniel Mendelevitch, Maciej
  Kilian, Dominik Lorenz, Yam Levi, Zion English, Vikram Voleti, Adam Letts,
  et~al.
\newblock Stable video diffusion: Scaling latent video diffusion models to
  large datasets.
\newblock \emph{arXiv preprint arXiv:2311.15127}, 2023{\natexlab{a}}.

\bibitem[Blattmann et~al.(2023{\natexlab{b}})Blattmann, Rombach, Ling,
  Dockhorn, Kim, Fidler, and Kreis]{blattmann2023align}
Andreas Blattmann, Robin Rombach, Huan Ling, Tim Dockhorn, Seung~Wook Kim,
  Sanja Fidler, and Karsten Kreis.
\newblock Align your latents: High-resolution video synthesis with latent
  diffusion models.
\newblock In \emph{2023 IEEE/CVF Conference on Computer Vision and Pattern
  Recognition (CVPR)}, pages 22563--22575. IEEE, 2023{\natexlab{b}}.

\bibitem[Brooks et~al.(2023)Brooks, Holynski, and
  Efros]{brooks2022instructpix2pix}
Tim Brooks, Aleksander Holynski, and Alexei~A Efros.
\newblock Instructpix2pix: Learning to follow image editing instructions.
\newblock In \emph{2023 IEEE/CVF Conference on Computer Vision and Pattern
  Recognition (CVPR)}, pages 18392--18402. IEEE, 2023.

\bibitem[Chefer et~al.(2024)Chefer, Zada, Paiss, Ephrat, Tov, Rubinstein, Wolf,
  Dekel, Michaeli, and Mosseri]{chefer2024stillmoving}
Hila Chefer, Shiran Zada, Roni Paiss, Ariel Ephrat, Omer Tov, Michael
  Rubinstein, Lior Wolf, Tali Dekel, Tomer Michaeli, and Inbar Mosseri.
\newblock Still-moving: Customized video generation without customized video
  data.
\newblock \emph{ACM Transactions on Graphics (TOG)}, 43\penalty0 (6):\penalty0
  1--11, 2024.

\bibitem[Chen et~al.(2025{\natexlab{a}})Chen, Zhao, Xu, and
  Lan]{chen2025jointtuner}
Fangda Chen, Shanshan Zhao, Chuanfu Xu, and Long Lan.
\newblock Jointtuner: Appearance-motion adaptive joint training for customized
  video generation.
\newblock \emph{arXiv preprint arXiv:2503.23951}, 2025{\natexlab{a}}.

\bibitem[Chen et~al.(2025{\natexlab{b}})Chen, Li, Ma, Liu, Liu, Zhang, Li, Li,
  Zhou, He, and Wu]{chen2025phantomdata}
Zhuowei Chen, Bingchuan Li, Tianxiang Ma, Lijie Liu, Mingcong Liu, Yi Zhang,
  Gen Li, Xinghui Li, Siyu Zhou, Qian He, and Xinglong Wu.
\newblock Phantom-data : Towards a general subject-consistent video generation
  dataset, 2025{\natexlab{b}}.

\bibitem[Deng et~al.(2025)Deng, Yin, Guo, Wang, Fang, Yuan, Yang, Wang, Liu,
  Huang, et~al.]{deng2025magref}
Yufan Deng, Yuanyang Yin, Xun Guo, Yizhi Wang, Jacob~Zhiyuan Fang, Shenghai
  Yuan, Yiding Yang, Angtian Wang, Bo Liu, Haibin Huang, et~al.
\newblock Magref: Masked guidance for any-reference video generation with
  subject disentanglement.
\newblock \emph{arXiv preprint arXiv:2505.23742}, 2025.

\bibitem[Esser et~al.(2024)Esser, Kulal, Blattmann, Entezari, M{\"u}ller,
  Saini, Levi, Lorenz, Sauer, Boesel, et~al.]{esser2024sd3}
Patrick Esser, Sumith Kulal, Andreas Blattmann, Rahim Entezari, Jonas
  M{\"u}ller, Harry Saini, Yam Levi, Dominik Lorenz, Axel Sauer, Frederic
  Boesel, et~al.
\newblock Scaling rectified flow transformers for high-resolution image
  synthesis.
\newblock In \emph{Forty-first international conference on machine learning},
  2024.

\bibitem[Fei et~al.(2025)Fei, Li, Qiu, Wang, Dou, Wang, Xu, Fan, Chen, Li,
  et~al.]{fei2025skyreelsa2}
Zhengcong Fei, Debang Li, Di Qiu, Jiahua Wang, Yikun Dou, Rui Wang, Jingtao Xu,
  Mingyuan Fan, Guibin Chen, Yang Li, et~al.
\newblock Skyreels-a2: Compose anything in video diffusion transformers.
\newblock \emph{arXiv preprint arXiv:2504.02436}, 2025.

\bibitem[{Gemma Team}(2026)]{gemma4}
{Gemma Team}.
\newblock {Gemma 4} technical report.
\newblock \emph{arXiv preprint arXiv:2607.02770}, 2026.

\bibitem[Guo et~al.(2023)Guo, Yang, Rao, Liang, Wang, Qiao, Agrawala, Lin, and
  Dai]{guo2023animatediff}
Yuwei Guo, Ceyuan Yang, Anyi Rao, Zhengyang Liang, Yaohui Wang, Yu Qiao,
  Maneesh Agrawala, Dahua Lin, and Bo Dai.
\newblock Animatediff: Animate your personalized text-to-image diffusion models
  without specific tuning.
\newblock \emph{arXiv preprint arXiv:2307.04725}, 2023.

\bibitem[Hu et~al.(2021)Hu, Shen, Wallis, Allen-Zhu, Li, Wang, Wang, and
  Chen]{hu2021lora}
Edward~J Hu, Yelong Shen, Phillip Wallis, Zeyuan Allen-Zhu, Yuanzhi Li, Shean
  Wang, Lu Wang, and Weizhu Chen.
\newblock Lora: Low-rank adaptation of large language models.
\newblock \emph{arXiv preprint arXiv:2106.09685}, 2021.

\bibitem[Hu et~al.(2025)Hu, Yu, Zhou, Liang, Zhou, Lin, and
  Lu]{hu2025hunyuancustom}
Teng Hu, Zhentao Yu, Zhengguang Zhou, Sen Liang, Yuan Zhou, Qin Lin, and
  Qinglin Lu.
\newblock Hunyuancustom: A multimodal-driven architecture for customized video
  generation.
\newblock \emph{arXiv preprint arXiv:2505.04512}, 2025.

\bibitem[Huang et~al.(2025{\natexlab{a}})Huang, Wu, Chung, Chang, Yang, and
  Wang]{huang2025videomage}
Chi-Pin Huang, Yen-Siang Wu, Hung-Kai Chung, Kai-Po Chang, Fu-En Yang, and
  Yu-Chiang~Frank Wang.
\newblock Videomage: Multi-subject and motion customization of text-to-video
  diffusion models.
\newblock In \emph{2025 IEEE/CVF Conference on Computer Vision and Pattern
  Recognition (CVPR)}, pages 17603--17612. IEEE, 2025{\natexlab{a}}.

\bibitem[Huang et~al.(2025{\natexlab{b}})Huang, Miao, Yang, Ma, and
  Liao]{huang2025vivid4d}
Jiaxin Huang, Sheng Miao, BangBang Yang, Yuewen Ma, and Yiyi Liao.
\newblock Vivid4d: Improving 4d reconstruction from monocular video by video
  inpainting, 2025{\natexlab{b}}.

\bibitem[Janson et~al.(2024)Janson, Popa, and Belilovsky]{janson2024towards}
Paul Janson, Tiberiu Popa, and Eugene Belilovsky.
\newblock Towards motion from video diffusion models, 2024.

\bibitem[Ji et~al.(2025)Ji, Luo, Chen, Tu, Wang, and Zhao]{ji2025layerflow}
Sihui Ji, Hao Luo, Xi Chen, Yuanpeng Tu, Yiyang Wang, and Hengshuang Zhao.
\newblock Layerflow: A unified model for layer-aware video generation.
\newblock In \emph{Proceedings of the Special Interest Group on Computer
  Graphics and Interactive Techniques Conference Conference Papers}, pages
  1--10, 2025.

\bibitem[Jiang et~al.(2025)Jiang, Han, Mao, Zhang, Pan, and Liu]{jiang2025vace}
Zeyinzi Jiang, Zhen Han, Chaojie Mao, Jingfeng Zhang, Yulin Pan, and Yu Liu.
\newblock {VACE}: All-in-one video creation and editing.
\newblock In \emph{Proceedings of the IEEE/CVF International Conference on
  Computer Vision (ICCV)}, pages 17191--17202. IEEE, 2025.

\bibitem[Kim et~al.(2026)Kim, Zhang, Jin, Cho, Dai, Park, and
  Luo]{kim2025zeroshot}
Daneul Kim, Jingxu Zhang, Wonjoon Jin, Sunghyun Cho, Qi Dai, Jaesik Park, and
  Chong Luo.
\newblock Learning zero-shot subject-driven video generation using 1\% compute.
\newblock In \emph{European Conference on Computer Vision}, pages 580--598.
  Springer, 2026.

\bibitem[{Kling AI}(2026)]{klingai2026kling4flash}
{Kling AI}.
\newblock Introducing {Kling 4.0}: Visual realism, creative control, and
  next-level storytelling.
\newblock
  \url{https://kling.ai/blog/kling40-kling-visual-realism-creative-control-introducing-storytelling},
  2026.

\bibitem[Kong et~al.(2024)Kong, Tian, Zhang, Min, Dai, Zhou, Xiong, Li, Wu,
  Zhang, et~al.]{kong2024hunyuanvideo}
Weijie Kong, Qi Tian, Zijian Zhang, Rox Min, Zuozhuo Dai, Jin Zhou, Jiangfeng
  Xiong, Xin Li, Bo Wu, Jianwei Zhang, et~al.
\newblock Hunyuanvideo: A systematic framework for large video generative
  models.
\newblock \emph{arXiv preprint arXiv:2412.03603}, 2024.

\bibitem[Li et~al.(2026)Li, Qian, Su, diao, Xia, Liu, Yang, Zhang, and
  Yuan]{li2025bindweave}
Zhaoyang Li, Dongjun Qian, Kai Su, qishuai diao, Xiangyang Xia, Chang Liu,
  Wenfei Yang, Tianzhu Zhang, and Zehuan Yuan.
\newblock Bindweave: Subject-consistent video generation via cross-modal
  integration.
\newblock In \emph{International Conference on Learning Representations}, pages
  107960--107979, 2026.

\bibitem[Lipman et~al.(2022)Lipman, Chen, Ben-Hamu, Nickel, and
  Le]{lipman2022flow}
Yaron Lipman, Ricky~TQ Chen, Heli Ben-Hamu, Maximilian Nickel, and Matt Le.
\newblock Flow matching for generative modeling.
\newblock \emph{arXiv preprint arXiv:2210.02747}, 2022.

\bibitem[Liu et~al.(2025{\natexlab{a}})Liu, Wang, Ma, Hu, Wei, and
  Kang]{liu2025separate}
Huijie Liu, Jingyun Wang, Shuai Ma, Jie Hu, Xiaoming Wei, and Guoliang Kang.
\newblock Separate motion from appearance: Customizing motion via customizing
  text-to-video diffusion models.
\newblock In \emph{Proceedings of the 33rd ACM International Conference on
  Multimedia}, pages 9227--9236, 2025{\natexlab{a}}.

\bibitem[Liu et~al.(2025{\natexlab{b}})Liu, Ma, Li, Chen, Liu, Li, Zhou, He,
  and Wu]{liu2025phantom}
Lijie Liu, Tianxiang Ma, Bingchuan Li, Zhuowei Chen, Jiawei Liu, Gen Li, Siyu
  Zhou, Qian He, and Xinglong Wu.
\newblock Phantom: Subject-consistent video generation via cross-modal
  alignment.
\newblock In \emph{Proceedings of the IEEE/CVF International Conference on
  Computer Vision (ICCV)}, pages 14951--14961. IEEE, 2025{\natexlab{b}}.

\bibitem[Liu et~al.(2022)Liu, Gong, and Liu]{liu2022rectified}
Xingchao Liu, Chengyue Gong, and Qiang Liu.
\newblock Flow straight and fast: Learning to generate and transfer data with
  rectified flow.
\newblock \emph{arXiv preprint arXiv:2209.03003}, 2022.

\bibitem[Loshchilov and Hutter(2017)]{loshchilov2017adamw}
Ilya Loshchilov and Frank Hutter.
\newblock Decoupled weight decay regularization.
\newblock \emph{arXiv preprint arXiv:1711.05101}, 2017.

\bibitem[Mou et~al.(2025)Mou, Lei, Wang, Liu, and Daniilidis]{mou2025dimo}
Linzhan Mou, Jiahui Lei, Chen Wang, Lingjie Liu, and Kostas Daniilidis.
\newblock Dimo: Diverse 3d motion generation for arbitrary objects.
\newblock In \emph{2025 IEEE/CVF International Conference on Computer Vision
  (ICCV)}, pages 14357--14368. IEEE, 2025.

\bibitem[Nan et~al.(2025)Nan, Xie, Zhou, Fan, Yang, Chen, Li, Yang, and
  Tai]{nan2024openvid}
Kepan Nan, Rui Xie, Penghao Zhou, Tiehan Fan, Zhenheng Yang, Zhijie Chen, Xiang
  Li, Jian Yang, and Ying Tai.
\newblock Openvid-1m: A large-scale high-quality dataset for text-to-video
  generation, 2025.

\bibitem[Oquab et~al.(2023)Oquab, Darcet, Moutakanni, Vo, Szafraniec, Khalidov,
  Fernandez, Haziza, Massa, El-Nouby,
  et~al.]{oquab2024dinov2learningrobustvisual}
Maxime Oquab, Timoth{\'e}e Darcet, Th{\'e}o Moutakanni, Huy Vo, Marc
  Szafraniec, Vasil Khalidov, Pierre Fernandez, Daniel Haziza, Francisco Massa,
  Alaaeldin El-Nouby, et~al.
\newblock Dinov2: Learning robust visual features without supervision.
\newblock \emph{arXiv preprint arXiv:2304.07193}, 2023.

\bibitem[Peebles and Xie(2023)]{peebles2023dit}
William Peebles and Saining Xie.
\newblock Scalable diffusion models with transformers.
\newblock In \emph{2023 IEEE/CVF International Conference on Computer Vision
  (ICCV)}, pages 4172--4182. IEEE, 2023.

\bibitem[Qing et~al.(2024)Qing, Zhang, Wang, Wang, Wei, Zhang, Gao, and
  Sang]{qing2023higen}
Zhiwu Qing, Shiwei Zhang, Jiayu Wang, Xiang Wang, Yujie Wei, Yingya Zhang,
  Changxin Gao, and Nong Sang.
\newblock Hierarchical spatio-temporal decoupling for text-to-video generation.
\newblock In \emph{2024 IEEE/CVF Conference on Computer Vision and Pattern
  Recognition (CVPR)}, pages 6635--6645. IEEE, 2024.

\bibitem[Qu et~al.(2026)Qu, Cheng, Yang, Yang, Huang, Chow, Li, Wang, Chua, and
  Zeng]{qu2026vincienext}
Leigang Qu, Feng Cheng, Ziyan Yang, Bangbang Yang, Zhaoyang Huang, Wei Chow,
  Yicong Li, Wenjie Wang, Tat-Seng Chua, and Yan Zeng.
\newblock Vincie-next: Unlocking video editing from images via in-context
  modeling, 2026.

\bibitem[Radford et~al.(2021)Radford, Kim, Hallacy, Ramesh, Goh, Agarwal,
  Sastry, Askell, Mishkin, Clark, Krueger, and Sutskever]{pmlr-v139-radford21a}
Alec Radford, Jong~Wook Kim, Chris Hallacy, Aditya Ramesh, Gabriel Goh,
  Sandhini Agarwal, Girish Sastry, Amanda Askell, Pamela Mishkin, Jack Clark,
  Gretchen Krueger, and Ilya Sutskever.
\newblock Learning transferable visual models from natural language
  supervision, 2021.

\bibitem[Ressler-Antal et~al.(2025)Ressler-Antal, Fundel, Alaya, Baumann,
  Krause, Gui, and Ommer]{resslerantal2025dismo}
Thomas Ressler-Antal, Frank Fundel, Malek~Ben Alaya, Stefan~Andreas Baumann,
  Felix Krause, Ming Gui, and Bj{\"o}rn Ommer.
\newblock Dismo: disentangled motion representations for open-world motion
  transfer.
\newblock \emph{arXiv preprint arXiv:2511.23428}, 2025.

\bibitem[Sang et~al.(2026)Sang, Zhi, Gu, Liu, and Luo]{sang2025lynx}
Shen Sang, Tiancheng Zhi, Tianpei Gu, Jing Liu, and Linjie Luo.
\newblock Lynx: Towards high-fidelity personalized video generation.
\newblock In \emph{Proceedings of the IEEE/CVF Conference on Computer Vision
  and Pattern Recognition}, pages 9192--9202, 2026.

\bibitem[Seedance et~al.(2026)Seedance, Chen, Chen, Chen, Chen, Chen, Chen,
  Cheng, Cheng, Cheng, Chi, Chi, Cong, Cui, Ding, Dong, Du, Duanmu, Fan, Fang,
  Fang, Fang, Feng, Gao, Gu, Guo, Guo, Guo, Hao, Hao, He, He, He, Hoang, Hu,
  Hu, Hu, Huang, Huang, Huang, Huang, Jin, Jing, Kim, Lao, Leng, Li, Li, Li,
  Li, Li, Li, Li, Li, Li, Li, Li, Li, Liang, Liang, Liang, Liang, Liao, Lien,
  Lin, Lin, Ling, Ling, Liu, Liu, Liu, Liu, Liu, Liu, Liu, Liu, Liu, Lu, Lyu,
  Ma, Ma, Nie, Ning, Pan, Pan, Peng, Qu, Ren, Shen, Shi, Shi, Song, Sun, Sun,
  Sun, Tang, Tao, Tao, Wang, Wang, Wang, Wang, Wang, Wang, Wang, Wang, Wang,
  Wang, Wang, Wang, Wang, Wang, Wang, Wang, Wei, Wei, Wu, Wu, Wu, Wu, Wu, Wu,
  Wu, Wu, Wu, Wu, Wu, Xia, Xia, Xiao, Xu, Yang, Yang, Yang, Yang, Yang, Yang,
  Yang, Ye, Yi, Yin, You, Yuan, Zeng, Zeng, Zeng, Zhai, Zhai, Zhang, Zhang,
  Zhang, Zhang, Zhang, Zhang, Zhang, Zhang, Zhang, Zhang, Zhang, Zhang, Zhang,
  Zhao, Zhao, Zhao, Zhao, Zheng, Zheng, Zheng, Zheng, Zhu, and
  Zuo]{seedance2026seedance20advancingvideo}
Team Seedance, De Chen, Liyang Chen, Xin Chen, Ying Chen, Zhuo Chen, Zhuowei
  Chen, Feng Cheng, Tianheng Cheng, Yufeng Cheng, Mojie Chi, Xuyan Chi, Jian
  Cong, Qinpeng Cui, Fei Ding, Qide Dong, Yujiao Du, Haojie Duanmu, Junliang
  Fan, Jiarui Fang, Jing Fang, Zetao Fang, Chengjian Feng, Yu Gao, Diandian Gu,
  Dong Guo, Hanzhong Guo, Qiushan Guo, Boyang Hao, Hongxiang Hao, Haoxun He,
  Jiaao He, Qian He, Tuyen Hoang, Heng Hu, Ruoqing Hu, Yuxiang Hu, Jiancheng
  Huang, Weilin Huang, Zhaoyang Huang, Zhongyi Huang, Jishuo Jin, Ming Jing,
  Ashley Kim, Shanshan Lao, Yichong Leng, Bingchuan Li, Gen Li, Haifeng Li,
  Huixia Li, Jiashi Li, Ming Li, Xiaojie Li, Xingxing Li, Yameng Li, Yiying Li,
  Yu Li, Yueyan Li, Chao Liang, Han Liang, Jianzhong Liang, Ying Liang, Wang
  Liao, J.~H. Lien, Shanchuan Lin, Xi Lin, Feng Ling, Yue Ling, Fangfang Liu,
  Jiawei Liu, Jihao Liu, Jingtuo Liu, Shu Liu, Sichao Liu, Wei Liu, Xue Liu,
  Zuxi Liu, Ruijie Lu, Lecheng Lyu, Jingting Ma, Tianxiang Ma, Xiaonan Nie,
  Jingzhe Ning, Junjie Pan, Xitong Pan, Ronggui Peng, Xueqiong Qu, Yuxi Ren,
  Yuchen Shen, Guang Shi, Lei Shi, Yinglong Song, Fan Sun, Li Sun, Renfei Sun,
  Wenjing Tang, Boyang Tao, Zirui Tao, Dongliang Wang, Feng Wang, Hulin Wang,
  Ke Wang, Qingyi Wang, Rui Wang, Shuai Wang, Shulei Wang, Weichen Wang, Xuanda
  Wang, Yanhui Wang, Yue Wang, Yuping Wang, Yuxuan Wang, Zijie Wang, Ziyu Wang,
  Guoqiang Wei, Meng Wei, Di Wu, Guohong Wu, Hanjie Wu, Huachao Wu, Jian Wu,
  Jie Wu, Ruolan Wu, Shaojin Wu, Xiaohu Wu, Xinglong Wu, Yonghui Wu, Ruiqi Xia,
  Xin Xia, Xuefeng Xiao, Shuang Xu, Bangbang Yang, Jiaqi Yang, Runkai Yang, Tao
  Yang, Yihang Yang, Zhixian Yang, Ziyan Yang, Fulong Ye, Bingqian Yi, Xing
  Yin, Yongbin You, Linxiao Yuan, Weihong Zeng, Xuejiao Zeng, Yan Zeng, Siyu
  Zhai, Zhonghua Zhai, Bowen Zhang, Chenlin Zhang, Heng Zhang, Jun Zhang,
  Manlin Zhang, Peiyuan Zhang, Shuo Zhang, Xiaohe Zhang, Xiaoying Zhang, Xinyan
  Zhang, Xinyi Zhang, Yichi Zhang, Zixiang Zhang, Haiyu Zhao, Huating Zhao,
  Liming Zhao, Yian Zhao, Guangcong Zheng, Jianbin Zheng, Xiaozheng Zheng,
  Zerong Zheng, Kuan Zhu, and Feilong Zuo.
\newblock Seedance 2.0: Advancing video generation for world complexity, 2026.

\bibitem[{SenseNova}(2026)]{sensenova2026u15model}
{SenseNova}.
\newblock {SenseNova-U1.5-8B-MoT}.
\newblock Hugging Face model card, 2026.
\newblock Accessed November 19, 2026.

\bibitem[Shi et~al.(2025)Shi, Wu, Bai, Zhang, Qi, Tong, and Li]{shi2025det}
Qingyu Shi, Jianzong Wu, Jinbin Bai, Jiangning Zhang, Lu Qi, Yunhai Tong, and
  Xiangtai Li.
\newblock Decouple and track: Benchmarking and improving video diffusion
  transformers for motion transfer.
\newblock In \emph{2025 IEEE/CVF International Conference on Computer Vision
  (ICCV)}, pages 10995--11005. IEEE, 2025.

\bibitem[Sim{\'e}oni et~al.(2025)Sim{\'e}oni, Vo, Seitzer, Baldassarre, Oquab,
  Jose, Khalidov, Szafraniec, Yi, Ramamonjisoa, et~al.]{simeoni2025dinov3}
Oriane Sim{\'e}oni, Huy~V Vo, Maximilian Seitzer, Federico Baldassarre, Maxime
  Oquab, Cijo Jose, Vasil Khalidov, Marc Szafraniec, Seungeun Yi, Micha{\"e}l
  Ramamonjisoa, et~al.
\newblock Dinov3.
\newblock \emph{arXiv preprint arXiv:2508.10104}, 2025.

\bibitem[Su et~al.(2023)Su, Lu, Pan, Murtadha, Wen, and Liu]{su2021roformer}
Jianlin Su, Yu Lu, Shengfeng Pan, Ahmed Murtadha, Bo Wen, and Yunfeng Liu.
\newblock Roformer: Enhanced transformer with rotary position embedding, 2023.

\bibitem[Sun et~al.(2023)Sun, Pan, Ge, Li, Duan, Wu, Zhang, Zhou, Qin, Wang,
  Dai, Qiao, Wang, and Li]{sun2023journeydb}
Keqiang Sun, Junting Pan, Yuying Ge, Hao Li, Haodong Duan, Xiaoshi Wu, Renrui
  Zhang, Aojun Zhou, Zipeng Qin, Yi Wang, Jifeng Dai, Yu Qiao, Limin Wang, and
  Hongsheng Li.
\newblock {JourneyDB}: A benchmark for generative image understanding.
\newblock In \emph{Advances in Neural Information Processing Systems}, pages
  49659--49678. Curran Associates, Inc., 2023.

\bibitem[Tan et~al.(2025)Tan, Liu, Yang, Xue, and Wang]{tan2024ominicontrol}
Zhenxiong Tan, Songhua Liu, Xingyi Yang, Qiaochu Xue, and Xinchao Wang.
\newblock Ominicontrol: Minimal and universal control for diffusion
  transformer.
\newblock In \emph{2025 IEEE/CVF International Conference on Computer Vision
  (ICCV)}, pages 14940--14950. IEEE, 2025.

\bibitem[Wan et~al.(2025)Wan, Wang, Ai, Wen, Mao, Xie, Chen, Yu, Zhao, Yang,
  et~al.]{wan2025}
Team Wan, Ang Wang, Baole Ai, Bin Wen, Chaojie Mao, Chen-Wei Xie, Di Chen,
  Feiwu Yu, Haiming Zhao, Jianxiao Yang, et~al.
\newblock Wan: Open and advanced large-scale video generative models.
\newblock \emph{arXiv preprint arXiv:2503.20314}, 2025.

\bibitem[Wang et~al.(2026{\natexlab{a}})Wang, Sheng, Cai, Yang, Zhang, Yan,
  Deng, and Ye]{wang2026anyid}
Jiahao Wang, Hualian Sheng, Sijia Cai, Yuxiao Yang, Weizhan Zhang, Caixia Yan,
  Bing Deng, and Jieping Ye.
\newblock Anyid: Ultra-fidelity universal identity-preserving video generation
  from any visual references.
\newblock In \emph{Proceedings of the IEEE/CVF Conference on Computer Vision
  and Pattern Recognition}, pages 12808--12817, 2026{\natexlab{a}}.

\bibitem[Wang et~al.(2025)Wang, Mai, Shen, Liang, Tao, Wan, Zhang, Li, and
  Chen]{wang2024motioninversion}
Luozhou Wang, Ziyang Mai, Guibao Shen, Yixun Liang, Xin Tao, Pengfei Wan, Di
  Zhang, Yijun Li, and Ying-Cong Chen.
\newblock Motion inversion for video customization.
\newblock In \emph{Proceedings of the Special Interest Group on Computer
  Graphics and Interactive Techniques Conference Conference Papers}, pages
  1--12, 2025.

\bibitem[Wang et~al.(2026{\natexlab{b}})Wang, Song, Wu, Feng, Zhou, Wang, Wang,
  and Yang]{wang2026refalign}
Lei Wang, YuXin Song, Ge Wu, Haocheng Feng, Hang Zhou, Jingdong Wang, Yaxing
  Wang, and Jian Yang.
\newblock {RefAlign}: Representation alignment for reference-to-video
  generation.
\newblock \emph{arXiv preprint arXiv:2603.25743}, 2026{\natexlab{b}}.

\bibitem[Wei et~al.(2026)Wei, Liu, Wang, Peng, Xu, Wu, Zhang, He, Liu, Wang,
  Song, Li, Liu, and Zhou]{wei2026skyworkunipic30unified}
Hongyang Wei, Hongbo Liu, Zidong Wang, Yi Peng, Baixin Xu, Size Wu, Xuying
  Zhang, Xianglong He, Zexiang Liu, Peiyu Wang, Xuchen Song, Yangguang Li, Yang
  Liu, and Yahui Zhou.
\newblock Skywork {UniPic 3.0}: Unified multi-image composition via sequence
  modeling.
\newblock \emph{arXiv preprint arXiv:2601.15664}, 2026.

\bibitem[Wei et~al.(2024)Wei, Zhang, Qing, Yuan, Liu, Liu, Zhang, Zhou, and
  Shan]{wei2023dreamvideo}
Yujie Wei, Shiwei Zhang, Zhiwu Qing, Hangjie Yuan, Zhiheng Liu, Yu Liu, Yingya
  Zhang, Jingren Zhou, and Hongming Shan.
\newblock Dream video: Composing your dream videos with customized subject and
  motion.
\newblock In \emph{2024 IEEE/CVF Conference on Computer Vision and Pattern
  Recognition (CVPR)}, pages 6537--6549. IEEE, 2024.

\bibitem[Wu et~al.(2025{\natexlab{a}})Wu, Huang, Wu, Cheng, Ding, and
  He]{wu2025uno}
Shaojin Wu, Mengqi Huang, Wenxu Wu, Yufeng Cheng, Fei Ding, and Qian He.
\newblock Less-to-more generalization: Unlocking more controllability by
  in-context generation.
\newblock In \emph{Proceedings of the IEEE/CVF International Conference on
  Computer Vision (ICCV)}, pages 18682--18692. IEEE, 2025{\natexlab{a}}.

\bibitem[Wu et~al.(2025{\natexlab{b}})Wu, Zhang, Wang, Zhou, Zheng, Qi, Shan,
  and Li]{wu2024customcrafter}
Tao Wu, Yong Zhang, Xintao Wang, Xianpan Zhou, Guangcong Zheng, Zhongang Qi,
  Ying Shan, and Xi Li.
\newblock Customcrafter: Customized video generation with preserving motion and
  concept composition abilities.
\newblock In \emph{Proceedings of the AAAI Conference on Artificial
  Intelligence}, pages 8469--8477, 2025{\natexlab{b}}.

\bibitem[Wu et~al.(2026)Wu, Cheng, He, and Liu]{wu2026vibe}
Yunfeng Wu, Hongying Cheng, Zihao He, and Songhua Liu.
\newblock Vibe: ultra-high-resolution video synthesis born from pure images.
\newblock In \emph{European Conference on Computer Vision}, pages 337--353.
  Springer, 2026.

\bibitem[Xiao et~al.(2025)Xiao, Wang, Zhou, Yuan, Xing, Yan, Li, Wang, Huang,
  and Liu]{xiao2024omnigen}
Shitao Xiao, Yueze Wang, Junjie Zhou, Huaying Yuan, Xingrun Xing, Ruiran Yan,
  Chaofan Li, Shuting Wang, Tiejun Huang, and Zheng Liu.
\newblock {OmniGen}: Unified image generation.
\newblock In \emph{Proceedings of the IEEE/CVF Conference on Computer Vision
  and Pattern Recognition (CVPR)}, pages 13294--13304. IEEE, 2025.

\bibitem[Xiao et~al.(2024)Xiao, Zhou, Yang, and Pan]{xiao2024moft}
Zeqi Xiao, Yifan Zhou, Shuai Yang, and Xingang Pan.
\newblock Video diffusion models are training-free motion interpreter and
  controller, 2024.

\bibitem[Xu et~al.(2026{\natexlab{a}})Xu, Zhuo, Zhang, Pan, Wang, Chen, Yang,
  Jin, and Zhao]{xu2026imvideoedit}
Jiayang Xu, Fan Zhuo, Majun Zhang, Changhao Pan, Zehan Wang, Siyu Chen, Xiaoda
  Yang, Tao Jin, and Zhou Zhao.
\newblock Imvideoedit: Image-learning video editing via 2d spatial difference
  attention blocks.
\newblock \emph{arXiv preprint arXiv:2604.07958}, 2026{\natexlab{a}}.

\bibitem[Xu et~al.(2026{\natexlab{b}})Xu, Jia, and Bao]{xu2026discolora}
Xuancheng Xu, Gengyun Jia, and Bing-Kun Bao.
\newblock Disco-lora: Disentangled composition of content, style, and motion
  for multi-concept video customization.
\newblock \emph{arXiv preprint arXiv:2606.26668}, 2026{\natexlab{b}}.

\bibitem[Xu et~al.(2026{\natexlab{c}})Xu, Li, You, and Bao]{xu2025smrabooth}
Xuancheng Xu, Yaning Li, Sisi You, and Bing-Kun Bao.
\newblock Smrabooth: Subject and motion representation alignment for customized
  video generation.
\newblock In \emph{Proceedings of the IEEE/CVF Conference on Computer Vision
  and Pattern Recognition}, pages 16130--16141, 2026{\natexlab{c}}.

\bibitem[Yao et~al.(2025)Yao, Xie, Voleti, Jiang, and Jampani]{yao2025sv4d2}
Chun-Han Yao, Yiming Xie, Vikram Voleti, Huaizu Jiang, and Varun Jampani.
\newblock Sv4d 2.0: Enhancing spatio-temporal consistency in multi-view video
  diffusion for high-quality 4d generation.
\newblock In \emph{2025 IEEE/CVF International Conference on Computer Vision
  (ICCV)}, pages 13248--13258. IEEE, 2025.

\bibitem[Yu et~al.(2026)Yu, Tan, Chen, Liu, and Wang]{yu2026vifeedit}
Ruonan Yu, Zhenxiong Tan, Zigeng Chen, Songhua Liu, and Xinchao Wang.
\newblock Vifeedit: A video-free tuner of your video diffusion transformer.
\newblock \emph{arXiv preprint arXiv:2603.15478}, 2026.

\bibitem[Yu et~al.(2024)Yu, Kwak, Jang, Jeong, Huang, Shin, and
  Xie]{yu2024repa}
Sihyun Yu, Sangkyung Kwak, Huiwon Jang, Jongheon Jeong, Jonathan Huang, Jinwoo
  Shin, and Saining Xie.
\newblock Representation alignment for generation: Training diffusion
  transformers is easier than you think.
\newblock \emph{arXiv preprint arXiv:2410.06940}, 2024.

\bibitem[Yuan et~al.(2025)Yuan, He, Deng, Ye, Huang, Lin, Ma, Luo, and
  Yuan]{yuan2025opens2v}
Shenghai Yuan, Xianyi He, Yufan Deng, Yang Ye, Jinfa Huang, Bin Lin, Chongyang
  Ma, Jiebo Luo, and Li Yuan.
\newblock {OpenS2V-Nexus}: A detailed benchmark and million-scale dataset for
  subject-to-video generation.
\newblock In \emph{Advances in Neural Information Processing Systems}. Curran
  Associates, Inc., 2025.

\bibitem[Zhai et~al.(2024)Zhai, Lin, Yang, Li, Wang, Lin, Doermann, Yuan, and
  Wang]{zhai2024mcm}
Yuanhao Zhai, Kevin Lin, Zhengyuan Yang, Linjie Li, Jianfeng Wang, Chung-Ching
  Lin, David Doermann, Junsong Yuan, and Lijuan Wang.
\newblock Motion consistency model: Accelerating video diffusion with
  disentangled motion-appearance distillation.
\newblock \emph{Advances in Neural Information Processing Systems},
  37:\penalty0 111000--111021, 2024.

\bibitem[Zhang et~al.(2026{\natexlab{a}})Zhang, Gong, and
  Liu]{zhang2026flowmimic}
Dingyun Zhang, Lixue Gong, and Wei Liu.
\newblock Flowmimic: Mask-free visual editing and generation with pixel-pair
  warped flow field for online video editing data generation and modality
  mimicry.
\newblock \emph{arXiv preprint arXiv:2607.18227}, 2026{\natexlab{a}}.

\bibitem[Zhang et~al.(2025{\natexlab{a}})Zhang, Liao, Meng, Qin, and
  Wang]{zhang2025tora2}
Zhenghao Zhang, Junchao Liao, Xiangyu Meng, Long Qin, and Weizhi Wang.
\newblock Tora2: Motion and appearance customized diffusion transformer for
  multi-entity video generation.
\newblock In \emph{Proceedings of the 33rd ACM International Conference on
  Multimedia}, pages 9434--9443, 2025{\natexlab{a}}.

\bibitem[Zhang et~al.(2025{\natexlab{b}})Zhang, Teng, Yang, Cao, Wang, Gu,
  Tang, Guo, and Wang]{zhang2025kaleido}
Zhenxing Zhang, Jiayan Teng, Zhuoyi Yang, Tiankun Cao, Cheng Wang, Xiaotao Gu,
  Jie Tang, Dan Guo, and Meng Wang.
\newblock Kaleido: Open-sourced multi-subject reference video generation model.
\newblock \emph{arXiv preprint arXiv:2510.18573}, 2025{\natexlab{b}}.

\bibitem[Zhang et~al.(2026{\natexlab{b}})Zhang, Xu, Zhu, Chen, Du, He, and
  Yu]{zhang2026motionadapter}
Zhexin Zhang, Yangyang Xu, Yifeng Zhu, Long Chen, Yong Du, Shengfeng He, and
  Jun Yu.
\newblock Motionadapter: Video motion transfer via content-aware attention
  customization.
\newblock \emph{arXiv preprint arXiv:2601.01955}, 2026{\natexlab{b}}.

\bibitem[Zhao et~al.(2023)Zhao, Gu, Wu, Zhang, Liu, Wu, Keppo, and
  Shou]{zhao2023motiondirector}
Rui Zhao, Yuchao Gu, Jay~Zhangjie Wu, David~Junhao Zhang, Jiawei Liu, Weijia
  Wu, Jussi Keppo, and Mike~Zheng Shou.
\newblock Motiondirector: Motion customization of text-to-video diffusion
  models, 2023.

\bibitem[Zhou et~al.(2026)Zhou, Liu, Liu, Qiu, An, Ren, Liu, Huang, Ng, Xie,
  et~al.]{zhou2025saber}
Zijian Zhou, Shikun Liu, Haozhe Liu, Haonan Qiu, Zhaochong An, Weiming Ren,
  Zhiheng Liu, Xiaoke Huang, Kam-Woh Ng, Tian Xie, et~al.
\newblock Scaling zero-shot reference-to-video generation.
\newblock In \emph{Proceedings of the IEEE/CVF Conference on Computer Vision
  and Pattern Recognition}, pages 9253--9262, 2026.

\bibitem[Zi et~al.(2026)Zi, Yang, Zhou, Sun, Zhang, Liang, Wong, Huang, Zhang,
  and Li]{zi2026refvideo6mreliablereferencebaseddataset}
Bojia Zi, Xiaoyan Yang, Yu Zhou, Ruijie Sun, Lihan Zhang, Bin Liang, Kam-Fai
  Wong, Haibin Huang, Chi Zhang, and Xuelong Li.
\newblock {RefVideo-6M}: A reliable reference-based dataset for instructional
  video editing.
\newblock \emph{arXiv preprint arXiv:2608.26101}, 2026.

\end{thebibliography}
\end{document}